\documentclass[final,onefignum,onetabnum]{siamonline250211}

\usepackage[table]{xcolor}
\usepackage{titletoc}

\usepackage{amsmath,amssymb,amsfonts,mathrsfs,color, mathtools,crop, graphicx, bbm, tikz, subfig, todonotes}
\usepackage{nicematrix}
\usepackage{enumitem}
\setlist[itemize]{labelindent=10mm, leftmargin=*}
\setlist[enumerate]{labelindent=10mm, leftmargin=*}

\usepackage{hyperref}

\newsiamremark{example}{Example}
\newsiamremark{remark}{Remark}

\definecolor{plotred}{RGB}{192 0 0}
\definecolor{darkgreen}{rgb}{0.0, 0.39, 0.0}

\newcommand{\N}{\mathbb N}

\newcommand{\R}{\mathbb R}

\newcommand{\E}{{\mathbb E}}

\renewcommand{\P}{{\mathbb P}}
\DeclareMathOperator{\Ric}{Ric}
\DeclareMathOperator{\inj}{inj}

\DeclareMathOperator{\vcdim}{VC-dim}

\newcommand{\dist}{{\rm dist}}

\newcommand{\diam}{{\rm diam}}

\newcommand{\id}{\mathrm{id}}

\renewcommand{\H}{{\mathcal H}}

\newcommand{\LRa} {\Leftrightarrow}
\newcommand{\Ra} {\Rightarrow}

\renewcommand{\d}{\,\mathrm{d}}

\newcommand{\dx}{\,\mathrm{d}x}

\newcommand{\ds}{\,\mathrm{d}s}
\newcommand{\dt}{\,\mathrm{d}t}

\newcommand{\eps}{\varepsilon}
\newcommand{\average}{{\mathchoice {\kern1ex\vcenter{\hrule height.4pt
width 6pt depth0pt} \kern-9.7pt} {\kern1ex\vcenter{\hrule
height.4pt width 4.3pt depth0pt} \kern-7pt} {} {} }}

\allowdisplaybreaks

 \makeatletter
\@namedef{subjclassname@2020}{2020 Mathematics Subject Classification}
\makeatother

\newcommand{\B}{\mathcal{B}}

\newcommand{\one}{\mathbbm{1}}

\usepackage{lastpage}

\begin{document}

\ifpdf
\hypersetup{
  pdftitle={Generalization Bounds in Geometric Machine Learning with Applications to Active Learning},
  pdfauthor={Gokul Bhusal, Delanna Do, Ekaterina Merkurjev, Kevin Miller, and Stephan Wojtowytsch}
}
\fi

\title{Generalization Bounds in Geometric Machine Learning with Applications to Active Learning}

\author{Gokul Bhusal, Delanna Do, Ekaterina Merkurjev, Kevin Miller and Stephan Wojtowytsch}

\date{\today}

\maketitle

\begin{abstract}
Motivated by covering-based active learning algorithms, we prove generalization bounds for distance ball classifiers in Riemannian manifolds and graph approximations of Riemannian sub-manifolds of ambient Euclidean spaces under natural assumptions on the data distribution. In the sub-manifold setting, we additionally obtain generalization bounds for balls with respect to the ambient Euclidean distance which only rely on the intrinsic dimension of the data. The proofs build on covering arguments and we demonstrate that it is not generally possible to obtain analogous generalization guarantees relying only on VC-dimension bounds.
\end{abstract}



\section{Introduction}

The fundamental task of statistics is to draw conclusions about an object based on a finite number of observations, and to find guarantees on how well these conclusions reflect the properties of the real object, assuming that the observations have certain properties (independence, for example). Statistical learning theory in particular studies the performance of predictors selected from a `hypothesis class' of functions based on the finite data sample. The discrepancy between the predictor's performance on the known data sample and the underlying probability distribution is often called the `generalization gap'. 

There is a remarkable characterization of generalization in the context of binary classification in terms of a combinatorial measure of expressivity, the VC-dimension of the class. More precisely, if a hypothesis class has finite VC-dimension, then the generalization gap can be bounded by
\[
\sup_{h\in \mathcal H}\left(\mu\big(\{(x,y): h(x) \neq y\}\big) - \frac{\left|\{(x_i, y_i) : y_i \neq h(x_i)\}\right|}n\right)  < \eps
\]
with probability at least $1-\delta$, assuming that the number of known data points $n$ is larger than $C\log(1/\delta)/\eps^2$ for a universal constant $C>0$. Neither the rates nor constants depend on the probability measure $\mu$. Conversely, if the hypothesis class has infinite VC-dimension, then for any number of samples $n$, there exists a probability distribution $\mu$ on which one cannot achieve error $< 1/8$ with probability greater than $6/7$ based on at most $n$ samples. Thus, VC-dimension fully characterizes the closing of the generalization gap in a non-asymptotic worst case sense (`PAC learning'). We refer the reader to \cite[Chapters 3--6]{shalev2014understanding} for further details. 

In \cite{vcpaper}, we compute the VC-dimension of metric ball classifiers in various metric spaces. The problem is motivated by coverage-based active learning, which can be cast as a binary classification problem in which all points belong to the same class (i.e.\ the goal is to cover all known data samples). In several model spaces (Euclidean, hyperbolic, spherical), we show that the VC-dimension grows like $d+1$ (or, in the spherical setting, like $d+2$ if the radius of the ball can range e.g.\ between $0$ and $\infty$ -- see \cite{vcpaper} for a more precise statement). In $\R^d$ equipped with the $\ell^1$-norm, the VC-dimension of metric balls grows at least like $5d/3$ in $d$ and at most like $O(d\log d)$. Thus, in many important settings, the VC-dimension of metric balls grows slowly in the dimension of the ambient space. On the other hand, we demonstrate that the VC-dimension of metric ball classifiers may be arbitrarily large or infinite in general Riemannian manifolds and normed vector spaces respectively.

Even in cases where the VC-dimension is finite, it generally grows linearly in the space dimension. For data concentrated on a low- or moderate-dimensional sub-manifold of a much higher-dimensional ambient space, the resulting bounds may be far from sharp. In the extreme case where data lies exactly on a $k$-dimensional subspace of $\R^d$, the Euclidean classifier bound applies with $k$ in place of $d$. However, we demonstrate that the same is generally {\em not} true for data on a smooth $k$-dimensional graph in $\R^d$, even if the graph is globally close to a linear space in any given $C^m$-topology.

While finite VC-dimension is both necessary and sufficient for PAC-learnability, the PAC guarantees are often not required in full generality. We can, for instance, make weaker assumptions on the hypothesis class at the cost of making stronger assumptions on the distribution of data. VC-dimension is a combinatorial concept which can be highly sensitive to, for instance, minor changes to the center $x$ of the ball $1_{B_r(x)}$. If the data distribution $\mu$ is such that minor changes to $x$ only cause minor changes to $1_{B_r(x)}$ in $L^1(\mu)$, on the other hand, generalization bounds can be obtained by other means, such as covering arguments. Here, we address generalization guarantees based on covering bounds alongside those derived from VC-dimension.

As a particular instance, we observe that learning problems can be hard (depending on the dimension of an ambient embedding space) for general distributions, but easy (depending only on the intrinsic dimensionality of data) for `good' distributions, lending new support to a classical observation of \cite{narayanan2009sample}. This encompasses even problems for which intrinsic distances are merely approximated, e.g.\ from estimates using a point cloud.

\subsection{Setting and Notation}

Given a metric space $(X,d)$, we consider the families of closed and open balls
\begin{equation}\label{eq ball classes 1}
\B_r = \big\{\overline{B}_r(x) : x\in X\big\},  \qquad \B_r^\circ = \big\{B_r(x) : x\in X\big\}, \qquad \B = \bigcup_{r>0}\B_r, \qquad \B^\circ = \bigcup_{r>0}\B_r^\circ
\end{equation}
which we identify with their associated hypothesis classes of classifiers that assign labels 1 the interior of the ball and 0 to its complement, i.e.\ we identify $B_r(x)$ and $1_{B_r(x)}$.
Let $k\geq 1$. We denote the hypothesis class of classifiers associated to $k$-fold unions of sets in $\B$ by 
\[
\B^{k\cup}_r = \left\{ \bigcup_{i=1}^k B_i : B_1, ..., B_k \in \B_r \right\}, \qquad 
\B^{k\cup} = \left\{ \bigcup_{i=1}^k B_i : B_1, ..., B_k \in \B \right\}.
\]
We refer the reader to \cite{shalev2014understanding} for the definition and properties of VC-dimension as needed in Sections \ref{section vc generalization} and in particular \ref{section intrinsic dimension}.

\section{VC-dimension based Generalization of Metric Ball Classifiers}\label{section vc generalization}

In many important geometric spaces, the VC-dimension of metric ball classifiers is finite -- for instance, it is $d+1$ in $\R^d$ with the Euclidean norm \cite{dudley1979balls}.
By \cite[Lemma 3.2.3]{blumer1989learnability}, this also implies a bound on $k$-fold unions of balls
\begin{equation}\label{eq vc-dimension of unions}
    \vcdim(\B^{k\cup}) \leq 2k\log(3k)\cdot \vcdim(\B).
\end{equation}
This result implies that metric ball classifiers and classifiers associated to the union of metric balls generalize well in `good' metric spaces.

\begin{theorem} \label{thm:probability_bounds_using_VCdim}
    Suppose there are $n$ points $x_1, ..., x_n$ drawn i.i.d.\ from domain $X$ with respect to some probability measure $\mu$. Let $\hat \mu_n = \frac{1}{n}\sum_{i=1}^n \delta_{x_i}$ denote the empirical measure.
    
    For a given metric on $X$, if $\B$ has finite VC-dimension $\vcdim(\B)$ and $k\in \N$, then there exists a universal constant $C$ such that  
    \begin{align*}
        \P\left(\sup_{z_1, \dots, z_k\in X} \left|\mu\left(\bigcup_{j=1}^kB_r(z_j)\right) - \hat\mu_n\left(\bigcup_{j=1}^kB_r(z_j)\right)\right| \geq \epsilon \right) 
        &\leq \frac{1}{\epsilon} \cdot C \sqrt{\frac{\vcdim(\B^{k\cup})}{n}} \\
        &\leq \frac{1}{\epsilon} \cdot C \sqrt{\frac{2k\log(3k) \cdot \vcdim(\B)}{n}}.
    \end{align*}
\end{theorem}

The proof is given in Appendix \ref{apx:generalization_bounds}. Following our motivation in active learning, we presented the above result in a `coverage estimation' setting for measures, but note that the classification setting can be treated analogously.

The bound presented in \eqref{eq vc-dimension of unions} is reasonably sharp as the logarithmic dependence on $k$ in  is unavoidable: If $d \geq 3$, the VC-dimension of a $k$-fold union of half-spaces satisfies
\begin{align*}
    \vcdim(\H^{k\cup}) = \Omega \big( (d+1) \cdot k\log(k) \big)
\end{align*}
by \cite[Theorem 1]{csikos2019tight}. While metric ball classifiers and half-space classifiers are distinct, the former are {\em more} expressive: {\em Every set which can be shattered by half-spaces can also be shattered by balls, and every set which can be shattered by a $k$-fold union of half-spaces can be shattered by a $k$-fold union of balls.} Given a set, any fixed but sufficiently large radius suffices. 

\begin{corollary}\label{corollary vc-dimension union lower bound}
In $\R^d$ with the Euclidean norm
\[
\vcdim(\B^{k\cup}) \geq \vcdim(\B_r^{k\cup}) \geq \vcdim (\H^{k\cup}) =  \Omega \big( (d+1) \cdot k\log(k) \big).
\]
\end{corollary}

The corollary holds for collections both of closed and open balls. A bound similar to \eqref{eq vc-dimension of unions} holds for the more general hypothesis classes derived from boosting \cite[Lemma 10.3]{shalev2014understanding}, which aggregate simple geometric classifiers into complex predictors and handle not just unions, but also complements and intersections.

\section{Ambient dimension and intrinsic data dimension: Failure of VC-dimension bounds} \label{section intrinsic dimension}

In the previous section, we showed that VC-dimension provides a bound on the generalization of metric ball classifiers provided that the VC-dimension itself was bounded. 
Conversely, \cite[Theorem 17]{vcpaper} (restated below for the reader's convenience) shows that even if $(M,g)$ is a `nice' manifold, there exists a metric $\tilde g$ on $M$ which is conformally equivalent to $g$ but has arbitrarily large VC-dimension.

\begin{theorem}[Theorem 17 \cite{vcpaper}]
Let $(M,g)$ be a Riemannian manifold of dimension $d\geq 3$ and $n\in \mathbb N$. Then there exists a Riemannian metric $\tilde g$ on $M$ which is conformally equivalent to $g$ such that the hypothesis classes $\B_1, \B_1^\circ$ have VC-dimension at least $n$. If $M$ is non-compact, the VC-dimension may can be chosen to be infinite. 
\end{theorem}

The above theorem along with the Fundamental Theorem of PAC learning \cite[Theorem 6.8]{shalev2014understanding} imply in combination that there may be learning tasks which are not PAC learnable (or agnostic PAC learnable) in the class of metric ball classifiers when $(M,g)$ is a generic Riemannian manifold of dimension $d\geq 3$. 

VC-dimension bounds are data agnostic and thus depended on the ambient space dimension $d$. While this allows us to make broadly applicable statements that make no assumptions on the data, the above discussion showcases the limitations on the bounds that VC-dimension can provide on its own. We now proceed by introducing additional assumptions on the data in order to refine the generalization bounds of metric ball classifiers. 

One natural assumption on data is assume the data points to lie on or near a low- or moderate-dimensional subset (a linear subspace or smooth sub-manifold) of a much higher-dimensional ambient space. It is a natural question whether the `effective hypothesis class' for such applications is smaller than suggested by the ambient space dimension. 

For instance, the restriction of the Euclidean norm to a $k$-dimensional subspace $V$ of $\R^d$ is an inner product norm on $V$ and thus isometric to the Euclidean space $\R^k$. Thus, if the probability distribution of real data is known to be supported on a $k$-dimensional affine subspace of $\R^d$, we are `effectively' working with a hypothesis class of Euclidean balls on a $k$-dimensional space and the $k$-dimensional VC-bounds govern generalization. Note that, by choosing the center of a metric ball $x\notin V$, we generate an `effective hypothesis class' of $k$-dimensional balls $\B_{(0, r]}$ of varying radius from the hypothesis class $\B_r$ of $d$-dimensional balls of fixed radius (and similarly for other settings).

\begin{corollary}\label{corollary vc dimension subspace}
Consider the hypothesis class of metric ball classifiers $\B_r, \B_r^\circ, \B, \B^\circ$ with respect to the Euclidean distance on the \textbf{ambient} space $\R^d$.
\begin{enumerate} 
\item Let $V \subseteq \R^d$ be an affine subspace of dimension $k$. Then neither $\B$ nor $\B^\circ$ can shatter any subset $\mathcal X \subseteq V$ of $k+2$ points on $V$.
\item Consider the $k$-sphere 
\[S^{k} = \{x\in\R^d : \|x\|_2 = 1\text{ and } x_{k+2} = \dots = x_d = 0\}.\] 
\begin{itemize}
\item Then neither $\B_r$ nor $\B^\circ_r$ can shatter any subset $\mathcal X \subseteq S^k$ of $k+2$ points on $S^k$ if $r < 1$.
\item There exists a set $\mathcal X \subseteq S^k$ of $k+2$ points on $S^k$ which can be shattered by $\B_r^\circ$ if $r>1$ or by $\B_r$ if $r\geq 1$.
\item Consider the restricted hypothesis classes
\[
\widetilde \B_r^\circ = \{ B_r(x) : x\in S^k\}, \qquad \widetilde \B_r = \{ \overline{B_r(x)} : x\in S^k\}
\]
of balls centered at points on $S^k$. Neither $\tilde \B_r$ nor $\tilde \B^\circ_r$ can shatter any subset $\mathcal X \subseteq S^k$ of $k+2$ points on $S^k$ regardless of the radius $r$.
\end{itemize}
Lastly, because $S^k$ is contained in a $(k+1)$-dimensional linear subspace of $\R^d$, we immediately conclude that no subset of cardinality $k+3$ can be shattered.
\end{enumerate}
\end{corollary}

In general, it cannot be expected that real data lies {\em exactly} on a low-dimensional linear space, so it is natural to question whether the result is stable under small perturbations. Unfortunately, this is not the case. 

\begin{example}\label{example 2d graph}
Let $0<\eps \leq 1/\sqrt5$ and choose $\beta = \sqrt{1-\eps^2}$. Let 
\[
f_\eps(x) = \frac\eps{1-\eps^2} \,(x_1^2 - x_2^2).
\]
Then the hypothesis class $\B_1$ shatters the four-point set
\[
x_1 = (\beta, 0, \eps), \qquad x_2 = (-\beta, 0,\eps), \qquad x_3 = (0, \beta, -\eps), \qquad x_4 = (0, -\beta, -\eps).
\]
on the almost flat graph $\Gamma_\eps = \{(x, f_\eps(x)): x\in\R^2\}$.
To see that the set is shattered, one may consider points like the origin (all points), $\pm e_i$ for $i=1,2$ (one-point sets), $(0,0,\pm\eps)$ (two `opposite' points) and $(\pm \beta/2, \pm \beta/2, 0)$ (two `adjacent' points), and $(0, \pm \eps, \eps)$, $(\pm \eps, 0, -\eps)$ (three-point sets). For details, see Appendix \ref{appendix intrinsic vs ambient dimension}.
\end{example}

Naturally, as the ambient space is three-dimensional, no set of five or more points can be shattered by Euclidean balls.
With a slightly weaker guarantee in the general case, we show that a bound on the number of shattered points purely in terms of the intrinsic data dimension and independent of the co-dimension {\em cannot} be derived.

\begin{theorem}\label{theorem ambient dimension graph}
Let $k\leq d\in \mathbb N$, $\eps>0$, and $V = \R^k\times \{0_{d-k}\}\subseteq \R^d$. 
\begin{enumerate}
    \item There exist $N = \max\{k,\ d-k\}$ points $z_1, ..., z_N$ in $\R^d$ such that 
    \begin{itemize}
        \item $\|z_i\| = 1$ and $\dist(z_i, V) <\eps$ for all $i=1,\dots, N$, and
        \item $\{z_1, \dots, z_N\}$ is shattered by $\B_1$ where the centers of shattering balls may be chosen to be in $B_{\sqrt\eps}(0)$.
    \end{itemize}
    
    \item Let $\eps,\ \delta>0$. If $n \leq \max\{k,\ d-k\}$ and there exists $n$ points $x_1,\dots, x_n\in S^{k-1}\subset \R^k$ such that $\|x_i -x_j\| \geq \delta\in (0,1]$ for all $i\neq j$, then there exists $n$ points $z_1, ..., z_n \in \R^d$ that can be chosen to lie on the graph of a smooth function 
    \[
    f_{\eps,\delta} :V \to V^\bot
    \]
    such that the tensor of $m$-th derivatives of $f_{\eps,\delta}$ satisfies 
    \[
    \|D^mf_{\eps,\delta}\|_{L^\infty}\leq C_m\, (1-\eps^2)^{-m/2}\,\delta^{-m}\eps
    \]
    where $C_m$ depends on $m, d$ and $k$, but not $\eps, \delta$ or $n$. 
\end{enumerate}
\end{theorem}

\begin{remark}\label{remark ambient dimension graph}
    The second statement of Theorem \ref{theorem ambient dimension graph} bounds $n$ by assuming the existence of $n$  points $x_1,\dots, x_n\in S^{k-1}$ such that $\|x_i -x_j\| \geq \delta\in (0,1]$ for all $i\neq j$. We can guarantee the existence of at least
    \[
    n \geq \max\left\{2k,\ \sqrt{\frac 8\pi} \exp\left(\frac{(k-2)(2-\delta^2)^2}8\right) \right\}
    \]
   such points. Choosing $\eps$ small enough for given $\delta$, the norm of $f_{\eps,\delta}$ can be made arbitrarily small.
\end{remark}

The condition $\|z_i\|=1$ is selected along with $\dist(z_i,V)<\eps$ to ensure that $z_i$ truly appears $k$-dimensional at any length scale rather than a $d$-dimensional point cloud in a small ball around the origin.

In a noisy setting or submanifold-not-subspace setting, it is thus impossible to derive VC bounds on the `effective hypothesis class' derived from ambient space Euclidean balls which only depend on the intrinsic dimension of data and not the ambient space dimension, at least if the centers of balls are {\em not} required to lie exactly on the graph surface. Whether or not a natural barrier exists for a class of balls centered on the graph itself in the noiseless manifold setting remains open.

\section{Covering-based generalization bounds}\label{section covering generalization}

Generalization bounds due to VC-dimension estimates are powerful, but not always attainable. We have seen that in the sense of PAC-learning, metric ball classifiers may be hard to learn even on smooth compact Riemannian manifolds. Similarly, generalization bounds of probability distributions supported on smooth low-dimensional sub-manifolds of high-dimensional Euclidean may be governed not by the intrinsic data dimension, but the dimension of the ambient space.

In this section, we prove generalization bounds which only depend on the intrinsic dimension of data by different means under the assumption that the data-distribution satisfies a strong form of the `manifold hypothesis', i.e.\ that the data has low intrinsic dimension in a precise quantitative sense.

\subsection{Intrinsic balls}\label{section covering intrinsic}

Using an approach which avoids VC-dimension entirely and bounds generalization directly by covering arguments under stronger assumptions on the data distribution, we can prove the following.

\begin{theorem}\label{theorem generalization covering}
Let $(X,d)$ be a separable metric space and $\mu, \nu$ probability measures on (the Borel $\sigma$-algebra of) $X$. Let $r>0$ and assume that there exist $c, C, \delta_0, d >0$ such that
\begin{enumerate}
\item $\nu(B_\delta(x))\geq c\,\delta^d$ for all $\delta<\delta_0$ and $x\in X$.
\item $\mu\big(B_{r+\delta}(x) \setminus B_{r-\delta}(x)\big)\leq C\delta$ for all $\delta<\delta_0$ and $x\in X$.
\end{enumerate}
Assume that $k\in\N$ and $\eps< 4Ck\delta_0$.
If $x_1, \dots, x_n$ are independent samples from $\mu$ and $\hat \mu_n := \frac1n \sum_{i=1}^n\delta_{x_i}$ is their empirical measure, then for all sufficiently small $\eps>0$ we have
\begin{equation}\label{eq generalization bound}
\P\left(\sup_{z\in X^k} \left|\mu\left(\bigcup_{i=1}^kB_r(z_i)\right) - \hat\mu_n\left(\bigcup_{i=1}^kB_r(z_i)\right)\right| \geq \epsilon \right)
\leq 6\,\frac{\sqrt{\log 2 + k\log(1/c) + dk\,\log(8Ck/\eps)}}{\eps\,\sqrt n}
\end{equation}
where $\P = \mu^{\otimes n}$ denotes the joint distribution of $x_1,\dots, x_n$.
\end{theorem}

The assumption on $\nu$ is often referred to as a lower Ahlfors regularity condition. We note that the measures $\mu, \nu$ may be distinct.
The theorem has an immediate application for manifolds with suitably bounded curvatures, at least on `small enough' scales.

\begin{corollary}\label{corollary ricci bound}
Let $(M,g)$ be a compact $d$-dimensional Riemannian $C^\infty$-manifold with the natural $d$-dimensional (Hausdorff) measure $\H^d(M) = v$. Assume that the Ricci curvatures of $(M,g)$ satisfy $\Ric \geq (d-1)\,K g$ for some $K\in\mathbb R$ in the sense of quadratic forms.

Let $\mu$ be a probability distribution on $M$ which has a density $\rho$ with respect to $\H^d$ such that $0\leq \rho \leq A$, and assume that $x_1,\dots, x_n$ are random points in $M$, sampled independently with distribution $\mu$. Denote by $\hat\mu_n$ their empirical distribution. 

Let $0<r<\inj(M,g)$. Then there exists $\eps_0>0$ depending on the geometry of $(M,g)$ such that \eqref{eq generalization bound} holds for all $\eps<\eps_0$ with 
\[
c = \frac{\omega_d}{2v}, \qquad C = 2A\,d\omega_d \max_{s\in[0,2r]}\phi_K(s)^{d-1} \qquad\text{where } \phi_{K}(s) = 
\begin{cases}
\sin(\sqrt{K}s)/\sqrt{K} & K>0\\ s&K=0\\\sinh(\sqrt{|K|}s)/\sqrt{|K|} & K<0.
\end{cases}
\]
\end{corollary}

The result applies in particular to Riemannian sub-manifolds of $\R^D$ for $D>d$ with their intrinsic geometry. We believe that the smoothness requirements on $(M,g)$ can be relaxed to $C^k$ with $k\in \mathbb N$ sufficiently large, but we are not aware of a reference in which such smoothness conditions are carefully analyzed to this end and leave the question open for future work.

While we use the fact that the sectional curvatures of the compact Riemannian manifold $(M,g)$ are bounded from above in the proof of Corollary \ref{corollary ricci bound}, it only enters the statement implicitly as a smallness condition on $\eps_0$. By contrast, the lower Ricci curvature bound enters in the constant $C$ for the growth of spherical shells and cannot be disregarded by passing to a sufficiently small scale if the radius $r$ is fixed. Crucially, the Ricci curvature can be estimated from point clouds at least when they are sampled from the uniform distribution on a sufficiently smooth compact sub-manifold of $\R^D$ \cite{garcia2026continuum}.

Due to its covering-based nature, there exists some slack in the proof of Theorem \ref{theorem generalization covering} in that the metric $d$ on the space $X$ does not have to be known precisely for the conclusion to be valid, but only to sufficiently high precision. This applies e.g.\ when the manifold $(M,g)$ is not given, but reconstructed as a metric space from a point cloud in a high-dimensional ambient Euclidean space $\R^D$.

\begin{theorem}\label{theorem graph approximation of sub-manifold}
Assume that $(M,g), K, A, \rho, \eps_0,r, \mu, \hat\mu_n$ are as in Corollary \ref{corollary ricci bound}. Assume random distance estimates $d_{ij}$ are given (potentially depending on the sample $x_1,\dots, x_n$) such that
\[
\max_{i,j=1,\dots,n} \big|d_{ij} - d_{(M,g)}(x_i,x_j)\big|<\alpha\eps/k\qquad \text{for } \alpha = \frac1{2C}
\]
with probability at least $1-\gamma$ and set
\[
B_i := \{j =1,\dots, n : d_{ij}<r\}.
\]
Then  
\[
\P\left(\sup_{\substack{I\subseteq \{1,\dots,n\}\\ |I| \leq k}} \left| \mu\left(\bigcup_{i\in I} B_r(x_i)\right) - \frac{\left|\bigcup_{i\in I}B_i\right|}n\right| \geq \eps\right) \leq \gamma + \frac1\eps\,\sqrt{\frac{2k\,\log(2en)}{n}}.
\]
for all $\eps<\eps_0$ and $k=1,\dots,n$. If $\eps$ is taken slightly smaller, then also the estimate
\[
\P\left(\sup_{\substack{I\subseteq \{1,\dots,n\}\\ |I| \leq k}} \left|\mu\left(\bigcup_{i=1}^kB_r(x_i)\right) - \frac{\left|\bigcup_{i\in I}B_i\right|}n\right| \geq \epsilon \right)
\leq \gamma + 24\,\frac{\sqrt{\log 2 + k\log\left(\frac1c\right) + dk\,\log\left(16\frac{Ck}\eps\right)}}{\eps\,\sqrt n}
\]
holds for $k=1,\dots, n$ with the same constants $c,\ C$ as in Corollary \ref{corollary ricci bound}.
\end{theorem}

The first estimate is sharper for small $n$ and seemingly independent of the dimension of $M$ (although the convergence of empirical estimates $d_{ij}$ to true distances $d_{(M,g)}(x_i, x_j)$ depends on it, see below). It is obtained by bounding the generalization at the $n$ points $x_i$ directly without appealing to the geometry of $M$. The second estimate involves larger geometric constants derived from the generalization bound in Corollary \ref{corollary ricci bound} at {\em all} points $x\in M$, but it yields the faster asymptotic rate of convergence $n^{-1/2}$ rather than $\sqrt{(\log n)/n}$ as $n\to\infty$.

\begin{remark}\label{remark intrinsic distances}
Intrinsic geometric distances on sub-manifolds of Euclidean spaces can be estimated from point clouds in various settings.

\begin{enumerate}
\item A point cloud in $\R^d$ can be equipped with a graph structure whose vertices are the points. Two points $x_i, x_j$ are connected by an edge if $\|x_i-x_j\|<\eps$ for a threshold value $\eps $ (a geometric neighborhood or $\eps$-neighborhood graph) or if $x_i$ is among the $k$ nearest points to $x_j$ (a $k$-nearest neighbor or $k$NN digraph). Typically, the kNN digraph is symmetrized to an undirected graph.

Distances in this graph with edge weights $e_{ij} = \|x_i-x_j\|$ can be computed for instance by Dijkstra's algorithm. On a fully connected graph ($\eps = +\infty$), these distances coincide with the Euclidean distances by the triangle inequality, while they converge to intrinsic `data manifold' distances in $\eps_n$-neighborhood graphs where $\eps= \eps_n$ decreases slowly with the number of data points \cite{bernstein2000graph, alamgir2012shortest, arias2019unconstrained}. The decrease must occur in order to force paths to follow the manifold and must be slow in order for the graph to resemble $M$ at the resolution given by the random point samples.

If the same point cloud is used to obtain $\hat\mu_n$ and estimate intrinsic distances in this fashion, one can argue from \cite[Propositions 1 and 2]{arias2019unconstrained} that the approximation accuracy scales as 
\[
\qquad d_{ij} - \dist_{(M,g)}(x_i, x_j) = O\left(\max\left\{\eps_n^2, \frac{\delta_n}{\eps_n}\right\}\right)\qquad\text{where } \delta_n := \max_{x\in M} \min_{i=1,\dots, n}\|x-x_i\|
\]
is the filling length scale and $\delta_n \sim (n/\log n)^{-1/d}$. This is minimized when $\eps_n \sim \delta_n^{1/3}$ at a rate of convergence $(\log n / n)^{2/3d}$. To the best of our knowledge, a precise analysis over the entire manifold is not available.

In general, larger point clouds may be used to approximate manifold distances if $\mu$ is the distribution of only one class of points on $M$.

\item In the same setting, one may choose edge weights $e_{ij} = \|x_i-x_j\|^p$ for $p>1$ and recover `Fermat metrics' \cite{sajama2005estimating, mckenzie2019power, groisman2022nonhomogeneous, little2022balancing, trillos2024fermat} which allow for cheaper travel along the data manifold in high density regions of the data distribution. If $p>1$, short jumps are automatically preferred and even Dijkstra graph distances on the fully connected graph recover the `Fermat metric' (after suitable rescaling).

In \cite[Theorem 4.6]{little2022balancing}, the authors demonstrate that---under strong additional geometric assumptions---that the distance between the (rescaled) graph Fermat metric and the Fermat distance on the manifold is no worse than $O(n^{-1/2d}\log n)$ on average. The result holds for flat domains, i.e.\ the intrinsic and ambient dimension coincide, but it trivially generalizes for flat domains in a high-dimensional ambient space.

\item For a sub-manifold $M$ of $\R^d$, \cite{memoli2005distance} demonstrate that distances within $M$ can be approximated by distances within a tubular neighborhood $M_\delta = \{x\in\R^d : \dist(x,M)<\delta\}$ (estimated from a point cloud), which can be approximated using a Cartesian grid. Cartesian grids allow for more efficient discretizations than arbitrary point clouds, but due to the dependence on the ambient dimension, the technique is restricted to sub-manifolds of low-dimensional spaces.

\item \cite{calder2022hamilton} study an approximation of intrinsic distances based on the observation that distance functions solve the eikonal equation $\|\nabla u\| = 1$ (in the viscosity sense). For data sampled from a probability distribution on a domain $\Omega\subseteq\R^d$ and under regularity assumptions on domain and density (as well as uniform positivity and boundedness of the Lebesgue density), the authors prove the convergence of solutions to `graph-eikonal' equations to solutions to eikonal type equations in the domain $\Omega$. The authors prove results on fully connected graphs, but sketch in \cite[Remark 27]{calder2022hamilton} why the results are expected to hold on $k$-nearest neighbor graphs. This approach enjoys greater stability to large errors in the length of graph edges than e.g.\ shortest path distances in data graphs. Results on sub-manifolds rather than flat domains are not available, but expected to hold.
\end{enumerate}
\end{remark}

\subsection{Ambient space balls}

In view of Theorem \ref{theorem ambient dimension graph}, the hardness of learning metric ball classifiers on moderate-dimensional sub-manifolds of high-dimensional spaces generally depends not only on the intrinsic dimensionality of the data but also on that of the ambient space, even if the sub-manifold is merely the graph of a function. Under additional assumptions on the data distribution however and for metric balls centered on the data manifold itself, it can be relaxed in the same way as for intrinsic balls in Section \ref{section covering intrinsic}.

\begin{theorem}\label{theorem generalization ambient balls}
Let $R,\ \delta_0>0$, $L\in[0,1)$, $m\in \{1,\dots, d\}$ and $M\subseteq \R^d$ such that $v:= \H^m(M) < \infty$. Assume that for all $x_0\in M$, there exists a rigid motion $\phi(x) = O(x-x_0)$ and a function $f:\R^m \to \R^{d-m}$ such that the following are true:
\begin{enumerate}
\item $f(0) = 0_{d-m}$ and $f$ is Lipschitz-continuous with Lipschitz constant $L$.
\item $\phi(M\cap B_R(x_0)) = \Gamma_f \cap B_R(0)$ where $\Gamma_f = \{(x, f(x)): x\in B_R(0)\subset \R^m\}$.
\end{enumerate}
Assume that $\mu$ is a probability distribution on $M$ which has a bounded density $\rho:M\to[0,A]$ with respect to the $m$-dimensional Hausdorff measure on $M$. Assume that $x_1,\dots, x_n\in M$ are independent random samples from $\mu$ and denote $\hat\mu_n = \frac1n\sum_{i=1}^n \delta_{x_i}$. Then, if $r$ is so small that $r+\delta_0<R$, the bound \eqref{eq generalization bound} holds for all sufficiently small $\eps$ with
\[
c = \frac{\omega_m}{v\,(1+L^2)^{m/2}}, \qquad C = 2m\omega_mR^{m-1} \,A\,\frac{(1+L^2)^{m/2}}{1-L}.
\]
\end{theorem}

We note that the generalization bounds of Theorem \ref{theorem generalization ambient balls} are independent of the dimension of the ambient space, but derived for balls with center on the data manifold $M$. They apply in particular to balls centered at data points which are sampled from a probability distribution on $M$, an important case for applications. However, they are not fully comparable to the lower bound of Theorem \ref{theorem ambient dimension graph}.

The Lipschitz constant $L$ of $f$ in Theorem \ref{theorem generalization ambient balls} has to be small. With slightly higher regularity assumptions on $M$, this is not an issue: If $M$ is a $C^{1,\alpha}$-sub-manifold of $\R^d$, we can write it locally as a graph over its tangent space with $Df(0) = 0$, so
\begin{align*}
\|f(x) - f(y)\| &\leq \int_0^1 \|Df(tx+(1-t)y)\|\,\|x-y\|\dt \\
    &\leq \|x-y\|\int_0^1 [Df]_{C^{0,\alpha}}\,\|tx+(1-t)y\|^\alpha\dt\\
    &\leq \max\{\|x\|, \|y\|\}^\alpha\,[Df]_{C^{0,\alpha}} \,\|x-y\|
\end{align*}
i.e.\ the Lipschitz constant of $f$ grows as $r^\alpha$ on disks of radius $r$. In particular, we can guarantee that the assumptions will be met if $R$ is chosen sufficiently small. 

We conjecture that a similar result can be obtained assuming that $M$ is locally $C^1$-close to a quadratic surface rather than comparable to a plane as in the proof of Theorem \ref{theorem generalization ambient balls}. This is implied for $C^{2,\alpha}$-manifolds with $D f(0) = 0_{(d-m)\times m}$ under uniform bound assumptions on $D^2f(0)$ and $[D^2f]_{C^{0,\alpha}}$.

\section{Applications}\label{section applications}

We consider two applications of the learning-theoretic results.

\subsection{Active Learning}

Active learning algorithms aim to select points $p_{1},\dots, p_{k}$ from a much larger unlabeled dataset $X = \{x_1,\dots, x_n\}$ for annotation. To identify an informative subset, at least during the initial rounds of labeling, one aims to select the  `most representative' subset $\{p_{1},\dots, p_{k}\}$. Different definitions for `most representative' inspire different approaches with some taking on a geometric, coverage-based approach. One such algorithm, CoreSet \cite{sener2017active}, aims to find the set of points $\{p_1, ..., p_k\}$ and $r>0$ which
\[
    \text{minimize the smallest $r$ subject to $X \subset \bigcup_{j=1}^k B_r(p_j)$.}
\]
Another algorithm, ProbCover \cite{yehuda2022active}, selects the points $\{p_1, \dots, p_k\}$ which, for a given $r > 0$,
\[
    \text{maximize the number of covered points $\left|X \cap \bigcup_{j=1}^k B_r(p_j)\right|$}.
\]

\begin{figure}
    \centering
    \includegraphics[width=0.48\linewidth]{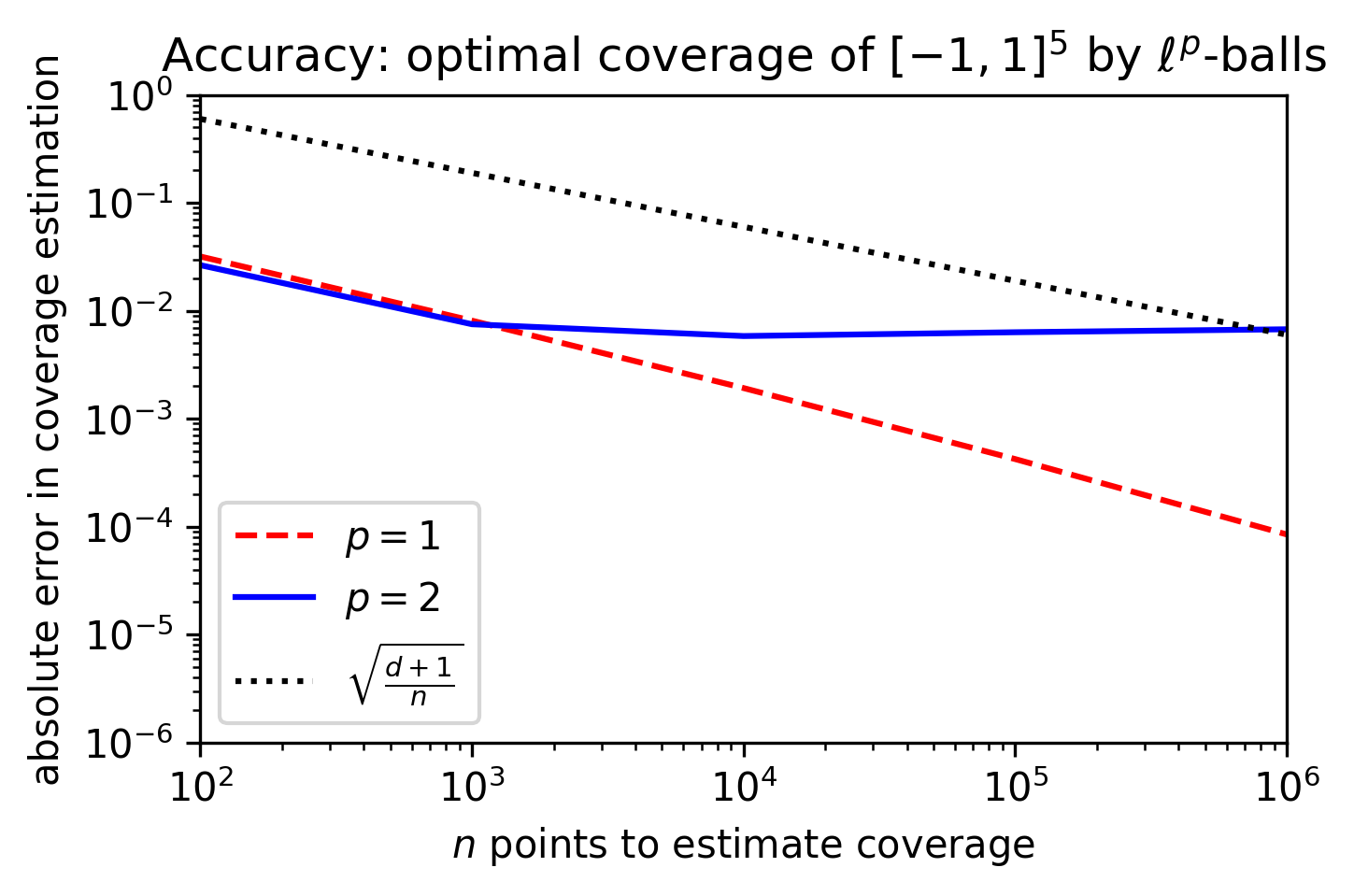}
    \includegraphics[width=0.48\linewidth]{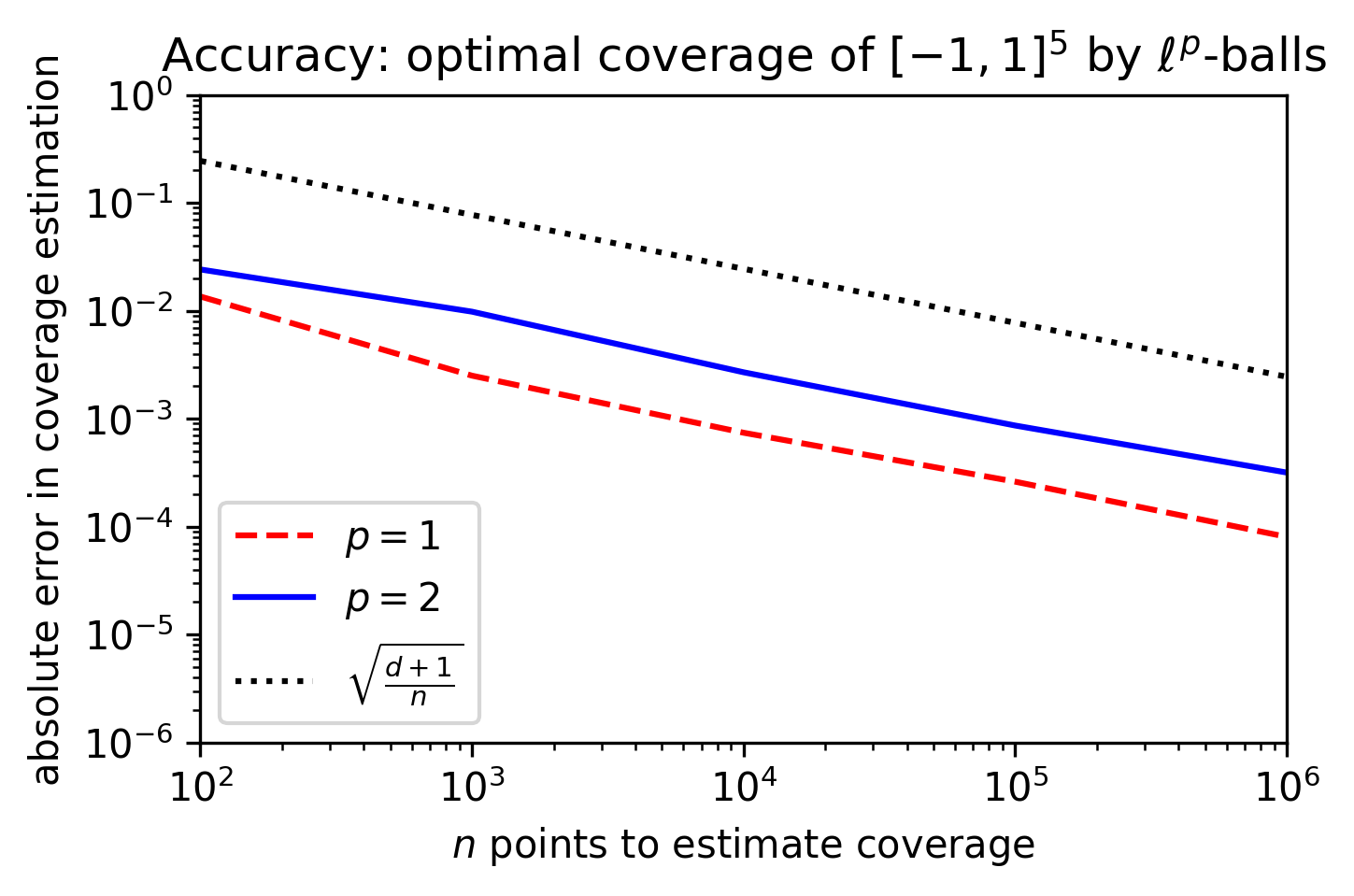}
\caption{\label{figure coverage by lp balls}
Given $x_1,\dots, x_n$ sampled uniformly from $[-1,1]^5$, we select the point $x_i$ which achieves the highest coverage of the empirical distribution, i.e.\ which maximizes $c_i:= \frac1n\sum_{j=1}^n 1_{\{\|x_i-x_j\|_p\leq 1\}}$ for $p\in\{1,2\}$ to estimate which fraction of $[-1,1]^d$ can be covered by an $\ell^p$-ball of radius $r=1$. We plot the discrepancy from the maximum coverage which is achieved by $B_1^p(0)$. Results are averaged over 100 runs.\\
To reduce computational complexity, we consider only $\min\{n, 500\}$ random indices (left plot) or $x_i$ such that $\|x_i\|_p \leq 1.1\cdot \min_j\|x_j\|_p$ (right plot). Despite the higher VC-dimension of the hypothesis class in $\ell^1$, the estimates are closer to the true coverage and as $n$ increases, the error from considering fewer centers dominates for $p=2$, but not $p=1$. As `spherical caps' carry more mass than caps at the vertices of the cross polytope, the coverage is more resilient towards a suboptimal choice of center. Effects due to using $x_i$ both for coverage estimation and as centers of balls for covering will be analyzed in a forthcoming article \cite{probcoverlimit}.
}
\end{figure}

We can cast coverage problems as a binary classification problem in which all points have label 1, i.e.\ the goal is to cover the entire data space. The learning problem of ProbCover is not realizable unless $r$ is sufficiently large. On the other hand, coverage for CoreSet is trivially realizable with a single ball of sufficiently large radius, but the structural risk minimization problem of solving the problem with small radius is hard. In both cases, labeled data points serve both as centers for the balls covering the data set and to estimate coverage of the true data range. The more general generalization bounds presented in Section \ref{section vc generalization} are naturally cast in terms of coverage estimation. In Figure \ref{figure coverage by lp balls}, we illustrate the optimal coverage by $\ell^p$-balls of $[-1,1]^d$ as estimated by centers of a sub-sample of a dataset and its convergence to the true coverage.

While both algorithms were originally introduced using Euclidean distances, they rely only on the metric structure of data (and could, in fact, be generalized to non-metric notions of data similarity). In a companion article \cite{bhusal2026fermat}, we explore ProbCover with Fermat metrics and find that it leads to an empirically more informative subset for data annotation.

\subsection{Metric balls and nearest neighbor classifiers}

Metric ball and $k$-nearest neighbor classifiers are two distinct classes of classifiers based on proximity in metric spaces. Despite obvious similarities---multiple close points with one label raise the likelihood of that label in both cases---there are clear differences. 

\subsubsection{Nearest neighbors}
Given a dataset $S = \{x_1,\dots, x_n\}$ of labeled points and a new point $x$, $k$-nearest neighbors (kNN) classifiers find the distance from $x$ to all points $x_i$, keeping track of the $k$ closest ones and predicting the label of the new point by majority vote. As new data is received, no training is necessary, but the computational complexity at deployment scales as $n d$ since all distances need to be computed. With pre-processing and storing data in suitable structures, the complexity can be reduced to $O(d\log n)$ by KD trees in low dimension and, at the cost of returning approximate nearest neighbors, to $O(dn^\rho)$ with $\rho<1$ by locality sensitive hashing.

The impact of a labeled point does not decay with distance: In general, the voting strength of a point is not weighted by inverse distance or similar. The classifiers treat both classes identically: Upon flipping the labels of known points, the labels of given points are also reversed (assuming that a tie break mechanism is also flipped or symmetric random to begin with).

\subsubsection{Unions of metric balls}

Metric ball and union-of-balls classifiers treat two classes differently: One is assigned the `interior domain' $B_r(x)$ or $\bigcup_{i=1}^b B_r(x_i)$ while the other is assigned its complement. They are potentially more light-weight than their kNN counterparts if $b\ll n$ since only the distance to the centers of the balls $x_1,\dots, x_b$ needs to be computed rather than to all points in $X$. A labeled point of the `interior type' has full control of the predicted label at a point up to a certain radius, even if points with the opposite label are nearby. On the other hand, its influence abruptly ends at the cut-off radius. 

Union-of-balls classifiers may require more extensive preparation to select centers and radii, unless simply all known points with a given label are selected as centers.

\subsubsection{Use cases}

Due to their fundamental asymmetry, union-of-balls classifiers are most naturally suited to problems with inherent asymmetry, such as a clear majority/minority divide. For instance, they naturally flag any newly received points which are sufficiently similar to known minority point candidates. In applications like fraud detection with a very pronounced gap between the number of legitimate and fraudulent transactions and a significant interest in avoiding false negatives, this describes a filter for potential candidates. In this case, $k$ could be chosen as the number of known fraudulent transactions in a given set.

\section*{Tool Use}

After the article was written by the human authors, {\tt Claude-Opus-5.5} was used to proofread the article and helped flag minor errors, both in terms of language/presentation and mathematical inconsistencies. No text in the article was generated by automated tools. No results in the article were obtained using artificial intelligence.

\section*{Acknowledgements}

The work of DD and SW was partly supported by grant NSF DMS-2424801. The work of EM was partly supported by grant NSF DMS-2512644.

\bibliographystyle{siamplain.bst}
\bibliography{bibliography.bib}

\begin{thebibliography}{10}

\bibitem{alamgir2012shortest}
{\sc M.~Alamgir and U.~Von~Luxburg}, {\em Shortest path distance in random
  k-nearest neighbor graphs}, arXiv preprint arXiv:1206.6381,  (2012).

\bibitem{arias2019unconstrained}
{\sc E.~Arias-Castro and T.~Le~Gouic}, {\em Unconstrained and
  curvature-constrained shortest-path distances and their approximation},
  Discrete \& Computational Geometry, 62 (2019), pp.~1--28.

\bibitem{bernstein2000graph}
{\sc M.~Bernstein, V.~De~Silva, J.~C. Langford, and J.~B. Tenenbaum}, {\em
  Graph approximations to geodesics on embedded manifolds}, tech. report,
  Technical report, Department of Psychology, Stanford University, 2000.

\bibitem{bhusal2026fermat}
{\sc G.~Bhusal, D.~Do, K.~Miller, E.~Merkurjev, and S.~Wojtowytsch}, {\em
  {Fermat ProbCover: Coverage-Based Active Learning on {F}ermat Distance
  Graphs}}, arXiv preprint arXiv:2611.13448,  (2026).

\bibitem{blumer1989learnability}
{\sc A.~Blumer, A.~Ehrenfeucht, D.~Haussler, and M.~K. Warmuth}, {\em
  Learnability and the vapnik-chervonenkis dimension}, Journal of the ACM
  (JACM), 36 (1989), pp.~929--965.

\bibitem{calder2022hamilton}
{\sc J.~Calder and M.~Ettehad}, {\em Hamilton-jacobi equations on graphs with
  applications to semi-supervised learning and data depth}, Journal of Machine
  Learning Research, 23 (2022), pp.~1--62.

\bibitem{csikos2019tight}
{\sc M.~Csik{\'o}s, N.~H. Mustafa, and A.~Kupavskii}, {\em Tight lower bounds
  on the {VC}-dimension of geometric set systems}, Journal of Machine Learning
  Research, 20 (2019), pp.~1--8.

\bibitem{probcoverlimit}
{\sc D.~Do}, {\em On the infinite data limit of a covering-based algorithm in
  active learning}, in preparation,  (2026).

\bibitem{vcpaper}
{\sc D.~Do, G.~Bhusal, K.~Miller, E.~Rapinchuk, and S.~Wojtowytsch}, {\em
  Vc-dimension of distance-ball classifiers in geometric machine learning},
  arXiv:2611.13337 [stat.ML],  (2026).

\bibitem{dudley1979balls}
{\sc R.~M. Dudley}, {\em Balls in $\mathbb{R}^k$ do not cut all subsets of k+ 2
  points}, Advances in Mathematics, 31 (1979), pp.~306--308.

\bibitem{gallot1990riemannian}
{\sc S.~Gallot, D.~Hulin, and J.~Lafontaine}, {\em Riemannian geometry},
  vol.~2, Springer, 1990.

\bibitem{trillos2024fermat}
{\sc N.~Garcia~Trillos, A.~Little, D.~McKenzie, and J.~M. Murphy}, {\em Fermat
  distances: Metric approximation, spectral convergence, and clustering
  algorithms}, Journal of machine learning research, 25 (2024), pp.~1--65.

\bibitem{garcia2026continuum}
{\sc N.~Garcia~Trillos and M.~Weber}, {\em Continuum limits of {O}llivier’s
  {R}icci curvature on data clouds: Pointwise consistency and global lower
  bounds}, Discrete \& Computational Geometry,  (2026), pp.~1--49.

\bibitem{gimeno2025fat}
{\sc V.~Gimeno~i Garcia and V.~Palmer}, {\em Fat equator effect and minimality
  in immersions and submersions of the sphere}, Transactions of the London
  Mathematical Society, 12 (2025), p.~e70008.

\bibitem{groisman2022nonhomogeneous}
{\sc P.~Groisman, M.~Jonckheere, and F.~Sapienza}, {\em Nonhomogeneous
  euclidean first-passage percolation and distance learning}, Bernoulli, 28
  (2022), pp.~255--276.

\bibitem{little2022balancing}
{\sc A.~Little, D.~McKenzie, and J.~M. Murphy}, {\em Balancing geometry and
  density: Path distances on high-dimensional data}, SIAM Journal on
  Mathematics of Data Science, 4 (2022), pp.~72--99.

\bibitem{mckenzie2019power}
{\sc D.~Mckenzie and S.~Damelin}, {\em Power weighted shortest paths for
  clustering euclidean data}, arXiv preprint arXiv:1905.13345,  (2019).

\bibitem{memoli2005distance}
{\sc F.~M{\'e}moli and G.~Sapiro}, {\em Distance functions and geodesics on
  submanifolds of $\mathbb{R}^d$ and point clouds}, SIAM Journal on Applied
  Mathematics, 65 (2005), pp.~1227--1260.

\bibitem{narayanan2009sample}
{\sc H.~Narayanan and P.~Niyogi}, {\em On the sample complexity of learning
  smooth cuts on a manifold.}, in COLT, 2009.

\bibitem{petersen2006riemannian}
{\sc P.~Petersen}, {\em Riemannian geometry}, Springer, 2006.

\bibitem{sajama2005estimating}
{\sc Sajama and A.~Orlitsky}, {\em Estimating and computing density based
  distance metrics}, in Proceedings of the 22nd international conference on
  Machine learning, 2005, pp.~760--767.

\bibitem{sener2017active}
{\sc O.~Sener and S.~Savarese}, {\em Active learning for convolutional neural
  networks: A core-set approach}, arXiv preprint arXiv:1708.00489,  (2017).

\bibitem{shalev2014understanding}
{\sc S.~Shalev-Shwartz and S.~Ben-David}, {\em Understanding machine learning:
  From theory to algorithms}, Cambridge university press, 2014.

\bibitem{vershynin2019high}
{\sc R.~Vershynin}, {\em High-dimensional probability}, Cambridge Series in
  Statistical and Probabilistic Mathematics, 47 (2019).

\bibitem{yehuda2022active}
{\sc O.~Yehuda, A.~Dekel, G.~Hacohen, and D.~Weinshall}, {\em Active learning
  through a covering lens}, Advances in Neural Information Processing Systems,
  35 (2022), pp.~22354--22367.

\end{thebibliography}

\appendix

\section{Proofs relating to VC-dimension}

\subsection{Ambient dimension and intrinsic data dimension: Subspaces and graphs}
\label{appendix intrinsic vs ambient dimension}

We begin by noting the favorable shattering behavior for data which lie precisely on a low-dimensional subspace.

\begin{proof}[Proof of Corollary \ref{corollary vc dimension subspace}]
Without loss of generality, take $V = \R^k\times \{0\}$. If $z\in\R^d$, write $z = (x,y)$ with $x\in \R^k$ and $y\in\R^{d-k}$. For $r>0$, we have $B_r(z) \cap V = B_{\sqrt{r^2 - \|y\|^2}}(x) \times \{0\}$ (empty if $\|y\|>r$), i.e.\ the `effective hypothesis class' is that of Euclidean balls in $\R^k$. A set of points $(x_1,0), \dots, (x_n,0)$ is therefore shattered by $\B(\R^d)$ if and only if $x_1,\dots, x_n$ is shattered by $\B(\R^k)$.

Using the same notation but splitting $\R^d= \R^{k+1}\times \R^{d-(k+1)}$, we note that 
\[
S^k \cap B_r(z) =\big(S^k\cap B_{\sqrt{r^2- \|y\|^2}}(x)\big) \times \{0_{d-(k+1)}\} \in \R^{k+1} \times \R^{d-(k+1)}. 
\]
The intersection of an ambient space Euclidean ball with a sphere is a spherical cap and thus an intrinsic ball. Specifically, in $\R^{k+1}$, we have
\[
S^k \cap B_r( s e_{k+1}) = \{(\hat x, x_{k+1}) \in S^k : \|\hat x\|^2 + (x_{k+1}-s)^2 < r^2\}.
\]
We simplify
\begin{align*}
r^2 &> \|\hat x\|^2 + (x_{k+1}-s)^2 
    = 1 - x_{k+1}^2 + x_{k+1}^2 - 2 x_{k+1}s + s^2 \\
    &= 1-2x_{k+1}s + s^2 = 1 + s^2 - 2s\,\langle x, e_{k+1}\rangle.
\end{align*}
This can be rewritten in terms of the spherical distance as
\[
d_{S^k}(x, e_{k+1}) = \arccos (\langle x, e_{k+1}\rangle) < \arccos\left(\frac{1+s^2-r^2}{2s}\right)
\]
since the $\arccos$ function is monotonically decreasing and assuming that the right hand side is well-defined. This is the case if and only if 
\[
-1\leq \frac{1+s^2-r^2}{2s} \leq 1 \quad\LRa\quad -2|s|\leq 1+s^2 -r^2 \leq 2|s| \quad \LRa \quad (1-|s|)^2 \leq r^2 \leq (1+|s|)^2
\]
and thus if and only if $1-|s| \leq r\leq 1+|s|$. By rotational symmetry, the intersection of an ambient space Euclidean ball $B_r(z) = B_r((x,y))$ with the sphere is either empty or an intrinsic metric ball of radius
\[
R = \arccos \left(\frac{1+ \|x\|^2 - (r^2 - \|y\|^2)}{2\|x\|}\right) = \arccos\left(\frac{1-r^2+ \|z\|^2}{2\|x\|}\right)\qquad\text{centered at } \frac x{\|x\|}
\]
if $x\neq 0$.
If $x=0$, the intersection is either empty or the entire sphere. The balls are largest for $y=0$, so we are able to represent radii $R\geq \pi/2$ if and only if we can achieve
\[
\frac{1+ \|x\|^2-r^2}{2\|x\|}\leq 0 \qquad\LRa\quad 1+ \|x\|^2 - r^2 < 0 \quad \LRa\quad r\geq 1.
\]
The non-strict inequality suffices for closed balls since it allows us to achieve the full set for shattering by the effective hypothesis class of balls of variable radius $\B_{(0,\pi/2)}(S^k)\cup \{S^k\}$, see \cite[Theorem 12]{vcpaper} for a detailed consideration of intrinsic balls on spheres. Conversely, if $r<1$, the balls of the `effective hypothesis class' have intrinsic radius $< \pi/2$ and cannot shatter $k+2$ points since $\vcdim(\B_{(0,\pi/2)}(S^k)) = k+1$ \cite[Theorem 12]{vcpaper}.
\end{proof}

\begin{proof}[Computations for Example \ref{example 2d graph}]
The hypothesis class $\B_1$ shatters the four point set
\[
x_1 = (\beta, 0, \eps), \qquad x_2 = (-\beta, 0,\eps), \qquad x_3 = (0, \beta, -\eps), \qquad x_4 = (0, -\beta, -\eps).
\]

\begin{itemize}
    \item All four points are in $\overline B_1(0)$.
    \item None of the points are in $\overline B_1(2e_1)$.
    \item The point $x_1$ is the only one of the four points lying in $\overline B_1(e_1)$.
    \item The points $x_1,x_2,x_3$ lie in $\overline B_1(0, \eps, \eps)$ but $x_4$ does not
    since
    \begin{align*}
    |x_1 - (0,\eps,\eps)|^2 &= |x_2 - (0,\eps,\eps)|^2 =  \beta^2 +\eps^2 = 1\\
    |x_4 - (0,\eps,\eps)| &= (\beta+\eps)^2 + \eps^2 > \beta^2 + \eps^2 = 1\\
    |x_3-(0,\eps,\eps)|^2 &= (\beta-\eps)^2 + (2\eps)^2 = \beta^2 -2\beta\eps + 5\eps^2 = 1 - 2\beta\eps + 4\eps^2\leq 1
    \end{align*}
    if 
    \[
    \beta\geq 2\eps \qquad \LRa \quad 1- \eps^2 \geq 4\eps^2 \qquad \LRa\quad \eps \leq \frac1{\sqrt 5}
    \]
    which is true by assumption.
    \item The points $x_1, x_3$ lie in the ball $\overline B_1(\beta/2, \beta/2,0)$ since
    \begin{align*}
    |x_1 - (\beta/2,\beta/2,0)|^2 &= 2(\beta/2)^2 + \eps^2 = \frac{\beta}2 + \eps^2 < 1\\
    |x_2 - (\beta/2,\beta/2,0)|^2 &= (3\beta/2)^2 + (\beta/2)^2 + \eps^2> \beta + \eps^2 = 1
    \end{align*}
    and analogously for $x_3,x_4$.
    \item The points $x_1,x_2$ lie in $B(0,0,\eps)$, but $x_3, x_4$ do not since
    \begin{align*}
    |x_1 - (0,0,\eps)|^2 &= |x_2 - (0,0,\eps)|^2 = \beta^2 <1\\
    |x_3 - (0,0,\eps)|^2 &= |x_4 - (0,0,\eps)|^2 = \beta^2 + (2\eps)^2 = 1+3\eps^2>1.
    \end{align*}
    \end{itemize}
    Up to a relabeling of points, these are the only subsets of
    $\{x_1,x_2,x_3,x_4\}$. Thus the set is shattered. 
\end{proof}

In the following, we present various examples of point sets which can be shattered by metric balls although they are `close to' being low-dimensional. 

\begin{proof}[Proof of Theorem \ref{theorem ambient dimension graph}]
{\bf First case: $n=k$.} Assume that $\eps < 4/k$. The hypothesis class $\B_1(\R^k)$ shatters the $k$ unit vectors $e_1, \dots, e_k$ using the centers
\[
\hat x_I = \sqrt{\frac \eps{|I|}}\sum_{i\in I}e_i\quad \text{for }I\subseteq\{1,\dots,n\}
\]
since
\[
\|x_j-\hat x_I\|_2^2 
    = \begin{cases}
    1+\sum_{i\in I} \frac{\eps}{|I|} & j\notin I\\
    \big(1- \sqrt{\eps/|I|}\big)^2 +\sum_{i\in I,\ i\neq j} \frac{\eps}{|I|} &j\in I
    \end{cases} 
= \begin{cases} 1+\eps &j\notin I\\
    1+\eps - 2\sqrt{\eps/|I|} &j\in I.
    \end{cases}
\]
Note that
\[
1+\eps - 2\sqrt{\eps/|I|} \leq 1+\eps - 2\sqrt{\eps/k} < 1\quad\LRa\quad \eps< 2\sqrt{\frac\eps k} \quad \LRa \quad \eps< \frac4k.
\]
The result is thus trivial since $\B_1(\R^d)$ restricts to $\B_{[0,1]}(\R^k)$, which in particular contains $\B_1(\R^k)$.
We thus set $z_i = (e_i, 0) \in \R^k\times \R^{d-k}$ and choose centers $\hat z_I = (\hat x_I, 0)$. The function $f_\eps\equiv 0$ satisfies all conditions.

{\bf Second case: $n = d-k$.} Let $x_1,\dots, x_n$ be any set of $n$ points in $\R^k$ such that $\|x_i\|=1$ for all $i$ and $y_i = e_i\in\R^{d-k}$ as for Case 1. We denote the corresponding centers for shattering $\{y_1,\dots, y_n\}$ by $\hat y_I$. 
Set $z_i := \big(\sqrt{1-\eps^2 }x_i,\ \eps y_i\big)$. This set is shattered by balls of radius $1$ centered at points $\hat z_I = (0, \eps\,\hat y_I)$ since
\[
\|z_j-\hat z_I\|_2^2 
    = 1 - \eps^2 + \eps^2\|y_i - \hat y_I\|^2 \leq 1 
    \qquad\LRa \quad \|y_i - \hat y_I\|^2 \leq 1.
\]

It remains to show that the points $z_i$ lie on the graph of a smooth function. Let $\eta \in C^\infty(\R)$ be a cut-off function such that $\eta(r) = 1$ if $r \leq 0$ and $\eta(r) = 0$ if $r\geq 1$. Then the function 
\[
f_\eps :\R^k\to \R^{d-k}, \qquad f_\eps(x) := \eps \sum_{i=1}^n \eta\left( 2\,\frac{\big\|x - \sqrt{1-\eps^2}\,x_i\big\|}{\sqrt{1-\eps^2}\,\delta}\right)\,y_i
\]
satisfies the assumptions. While the sum involves $n$ terms, the supports of the different `bumps' do not overlap, meaning that suprema of $\|D^mf(x)\|$ over $x$ are unaffected.

\end{proof}

The bound of Theorem \ref{theorem ambient dimension graph} is somewhat looser than that of Example \ref{example 2d graph} since we only rely on dimension $k$ or co-dimension $d-k$ for shattering rather than using both simultaneously.

\begin{proof}[Proof of Remark \ref{remark ambient dimension graph}]
The $2k$ points $e_1, \dots, e_k, -e_1, \dots, -e_k$ are always admissible. The exponential bound follows by a measure argument.
For $X\in S^{k-1}$, consider the spherical cap
\[
C(X, \alpha) = \{x\in S^{k-1} : \langle x, X\rangle > \alpha\}.
\]
If $x\in S^{k-1}\setminus C(X,\alpha)$, then
\[
\|X- x\|^2 = \|X\|^2 - 2\langle X, x\rangle + \|x\|^2 \geq 2(1-\alpha).
\]

It is well-known that a spherical cap in a high-dimensional space has small volume: With respect to the natural $(k-1)$-dimensional area measure (i.e.\ the Hausdorff measure $\H^{k-1}$) we have
\[
\frac{|C(e_k, \alpha)|}{|S^{k-1}|} = 
\frac{|\{x \in S^{k-1} : x_k > \alpha\}|}{|S^{k-1}|} 
    \leq \frac{|\{x \in S^{k-1} : x_k > \sin\alpha\}|}{|S^{k-1}|} \leq \frac12 \sqrt{\frac\pi2} \exp\left(- \frac{(k-2)\alpha^2}2\right)
\]
using the bound of \cite[Theorem B]{gimeno2025fat}. Naturally, the volume of the cap is independent of the choice of point $X$.
By the volume bound, we cannot cover $S^{k-1}$ using a union of fewer than
\[
N:= \left\lceil \frac1{\frac12 \sqrt{\frac\pi2} \exp\left(- \frac{(k-2)\alpha^2}2\right)}\right\rceil =  \left\lceil \sqrt{\frac 8\pi} \exp\left(\frac{(k-2)\alpha^2}2\right)\right\rceil
\]
spherical caps $C(x_1,\alpha), \dots, C(x_N, \alpha)$. In particular, we can inductively find $N$ points $x_i$ such that $\|x_i-x_j\| \geq \sqrt{2(1-\alpha)}$. The bound follows by solving
\[
\sqrt{2(1-\alpha)} = \delta \qquad \LRa \quad 2 - 2\alpha = \delta^2 \quad \LRa \quad \alpha = \frac{2-\delta^2}2.
\]
\end{proof}

\subsection{VC-dimension based generalization bounds}
\label{apx:generalization_bounds}

\begin{proof}[Proof of Theorem \ref{thm:probability_bounds_using_VCdim}]
We present the bound for $k=1$ as the notation is more transparent; the general case follows by applying the bound \eqref{eq vc-dimension of unions} of \cite{blumer1989learnability} with the same computation. Specifically:
    \begin{align*}
        \P\left(\sup_{x\in X} \big|\mu(B_r(x)) - \hat\mu_n(B_r(x))\big| \geq \epsilon \right) 
        &\leq \frac{1}{\epsilon} \cdot \E \left[ \sup_{x\in X} \big|\mu(B_r(x)) - \hat\mu_n(B_r(x))\big| \right] \\
        &=\frac{1}{\epsilon} \cdot \E \left[ \sup_{B_r(x) \in \mathcal \B} \left| \E\, 1_{B_r(x)}(X)  - \frac{1}{n} \sum_{i=1}^n 1_{B_r(x)}(X_i) \right| \right]  \\
        &\leq \frac{1}{\epsilon} \cdot C \sqrt{\frac{\vcdim(\B)}{n}}
    \end{align*}
    where the last inequality follows from \cite[Theorem 8.3.15]{vershynin2019high} for a universal constant $C$.
\end{proof}

\subsection{VC-dimension of unions of balls}

The proof combines two observations: A stability result as in \cite[Lemma 9]{vcpaper}, which states that a shattered set can in fact be shattered by a family of sets\footnote{\ At least for `nice' sets like half-spaces and balls.}\ for which the distance to the decision boundary remains uniformly positive, and the fact that half-spaces can be approximated locally by balls of large radius. 

\begin{proof}[Proof of Corollary \ref{corollary vc-dimension union lower bound}]
{\bf Step 1. Stable shattering.} Let $x_1, \dots, x_n$ be a set which is shattered by a $k$-fold union of closed half-spaces. We recall that finite unions of closed sets are closed. 

Let $I\subseteq \{1,\dots, n\}$ and $H_{I, 1}, \dots, H_{I,k}$ such that
\[
\{x_1, \dots, x_n\} \cap \bigcup_{j=1}^k H_{I,j} = \{x_i : i\in I\}.
\]
Recall that the distance between two disjoint sets, one closed and one compact, is always positive. The minimum of a finite collection of positive numbers is positive. Thus 
\[
\min\left\{\dist\left(x_i, \bigcup_{j=1}^k H_{I, j} \right) : I\subseteq\{1,\dots,n\} \text{ and }i\notin I\right\} >0.
\]
It is therefore possible to shift all half-spaces to their exterior normal direction by a non-vanishing amount without changing the intersection with $\{x_1,\dots, x_n\}$. The distance from $\{x_i : i\notin I\}$ to the boundary remains positive, while that of $\{x_i : i\in I\}$ to the boundary is newly guaranteed to be positive. 

We conclude that for every $I\subseteq \{1,\dots,n\}$ there exists a collection of closed half-spaces $H_{I, 1}', \dots, H_{I,k}'$ such that 
\[
\{x_i\}_{i=1}^n \cap \bigcup_{j=1}^k H_{I,j}' = \{x_i : i\in I\}\qquad\forall\ I\subseteq\{1,\dots,n\} \text{ and } \dist\left(\{x_i\}_{i=1}^n, \partial \bigcup_{j=1}^k H_{I,j}'\right)>0.
\]

{\bf Step 2. The expressivity of Euclidean balls.} Let $H = H_{w,b} = \{x : \langle w,x\rangle \geq b\}$ a closed half-space and $x\in H_{w,b}^\circ$. We want to approximate $H_{w,b}$ locally by balls of large radius. Note that
\[
\|z-tw\|^2 = \|z\|^2 - 2 t\langle w, z\rangle + t^2 \|w\|^2< (t\|w\|-b/\|w\|)^2 = t^2\|w\|^2 -2t b + b^2/\|w\|^2
\]
if and only if
\[
\|z\|^2 - b^2/\|w\|^2 < 2t \big(\langle w,z\rangle -b\big).
\]
In particular
\begin{enumerate}
\item If $z\in H_{w,b}^\circ$, then $z \in B_{t\|w\| - b/\|w\|}(tw)$ for all sufficiently large choices of $t$, specifically for all $t> (\|z\|^2 - b^2/\|w\|^2) / (\langle w,z\rangle - b)$.

\item Assume that $z\notin H_{w,b}$, i.e.\ $\langle w,z\rangle <b$. If $t> b/\|w\|^2$, then 
\begin{align*}
\|z\|^2 - b^2/\|w\|^2 - 2t \big(\langle w,z\rangle -b\big)
    &\geq \|z\|^2 - b^2/\|w\|^2 - 2\frac b{\|w\|^2} \big(\langle w,z\rangle -b\big)\\
    &= \|z\|^2 - 2 \left\langle \frac{b}{\|w\|}\,\frac{w}{\|w\|}, z\right\rangle + \frac{b^2}{\|w\|^2}\\
    &= \left\|z - \frac{b}{\|w\|}\,\frac{w}{\|w\|}\right\|^2 \geq 0,
\end{align*}
i.e.\ $z\notin B_{t\|w\|-b/\|w\|}(tw)$. 
\end{enumerate}
So if $K\subset H_{w,b}^\circ$ is compact (e.g.\ finite), and $t$ is sufficiently large, then
\[
K\subseteq B_{r(t)}(tw) \subseteq H_{w,b}\qquad\text{for }r(t) = t\|w\|-b/\|w\|.
\]
Thus for the purposes of shattering, large balls are indistinguishable from half-spaces. The same is true for a union of half-spaces. As the result holds for all large radii, it is sufficient to consider a single large radius given a {\em finite} union of half-spaces. 
\end{proof}

\section{Proofs relating to covering}
\subsection{Covering-based generalization bounds: An abstract result}

We recall an auxiliary result on the convergence of empirical measures.

\begin{lemma} \label{lm:empirical_measure_and_true_measure_bound}
Let $(X, \mathcal A, \mu)$ be a probability space and $S_1, ..., S_N \in \mathcal A$. Let $x_1, ..., x_n \in X$ be i.i.d.\ samples drawn with respect to $\mu$. Let $\hat \mu_n = \frac{1}{n}\sum_{i=1}^n \delta_{x_i}$ be the empirical measure. Then
\[
\E \left[ \underset{1 \leq j \leq N}{\max} \Big| \hat \mu_n(S_j) - \mu(S_j) \Big| \right] \leq  \sqrt{\frac{\log 2N}{2n}}.
\]
\end{lemma}

\begin{proof}
    For fixed $j \in \{1, ..., N\}$, $\one_{S_j}(x)$ is a Bernoulli random variable with mean $\mu(S_j)$. Therefore $-\mu(S_j)/n \leq \big(\one_{S_j}(x) - \mu(S_j)\big)/n \leq (1-\mu(S_j))/n$ is a bounded random variable with mean zero and a range of width $1/n$. Hence
\begin{align} \label{eq:moment_of_Y}
\E&\left[ \exp \Big(\lambda \cdot \big(\hat \mu_n(S_j) - \mu(S_j) \big) \Big)\right]\notag\\
    \notag &= \E \left[\exp \left(\frac{\lambda}{n} \cdot \sum_{i=1}^n \Big(\one_{S_j}(x_i) - \mu(S_j) \Big) \right)\right]\\
    \notag &= \prod_{i=1}^n \E \left[\exp \left(\frac{\lambda}{n} \cdot \Big(\one_{S_j}(x_i) - \mu(S_j)\Big) \right) \right]& \text{by independence} \\
    \notag &\leq \prod_{i=1}^n \exp \left( \frac{\lambda^2}{8n^2}\right)  &\text{by Hoeffding's Lemma} \\
        &= \exp \left( \frac{\lambda^2}{8n}\right)
\end{align}
Let $Y_j = \hat \mu_n(S_j) - \mu(S_j)$ and $Y_{N+j} = -Y_j$ for $j=1,\dots,N$. Then 
\begin{align*}
        \E \left[ \underset{1 \leq j \leq N}{\max} \Big| \hat \mu_n(S_j) - \mu(S_j) \Big| \right]
        &= \frac{1}{\lambda}  \log 
        \exp \left( \lambda\, \E \left[ \underset{1 \leq j \leq 2N}{\max} Y_j  \right] \right)  \\
        &\leq \frac{1}{\lambda} \log \left( \E \left[\exp \left(  \lambda \cdot \underset{1 \leq j \leq 2N}{\max} Y_j  \right) \right] \right) & \text{by Jensen's Inequality} \\
        &\leq \frac{1}{\lambda} \log \left( \sum_{j=1}^{2N} \E\big[ e^{\lambda Y_j}\big] \right) \\
        &\leq \frac{1}{\lambda} \cdot \log \left(2N\exp \left(\frac{\lambda^2}{8n}  \right) \right) & \text{by Equation (\ref{eq:moment_of_Y})}\\
        &= \frac{\log(2N)}{\lambda} + \frac{\lambda}{8n}.
    \end{align*}

    Optimizing for $\lambda$, we find that $\lambda = \sqrt{8n \log(2N)}$ gives us
    \[
    \E \left[ \underset{1 \leq j \leq N}{\max} \Big| \hat \mu_n(S_j) - \mu(S_j) \Big| \right] \leq \sqrt{\frac{\log(2N)}{2n}}.
    \]
\end{proof}

We are now in a position to prove the abstract covering result. 

\begin{proof}[Proof of Theorem \ref{theorem generalization covering}]
We first prove the result for a union of $k=1$ balls (i.e.\ for metric ball classifiers) and sketch below how to generalize the result.

Let $\eps > 0$. Pick some positive $\delta < \min\left(\frac{\eps}{4C}, \delta_0 \right)$. By the lower Ahlfors condition, there exists a finite $\delta$-cover with centers at $\hat x_1, \dots, \hat x_N \in X$, $N\leq \frac1c (2/\delta)^d$, i.e.\ $X = \bigcup_{i=1}^N B_\delta(\hat x_i)$. 

To see this, consider a maximal set of points $\mathcal X$ such that the balls $B_{\delta/2}(x)$ are disjoint for all $x\in\mathcal X$ (i.e.\ adding any additional points would violate this property). Since $X$ is separable (and hence second countable), any such subset is automatically at most countable. We observe that $X = \bigcup_{x\in\mathcal X} B_\delta(x)$ since otherwise, we could add any $z\in X\setminus \bigcup_{x\in\mathcal X} B_\delta(x)$ to $\mathcal X$ and make the set strictly larger. By the Ahlfors property and the $\sigma$-additivity of measures, we have
\[
1 = \nu(X) \geq \nu\left(\bigcup_{x\in\mathcal X} B_{\delta/2}(x)\right) = \sum_{x\in\mathcal X}\nu(B_{\delta/2}(x)) \geq \sum_{x\in\mathcal X} c(\delta/2)^d = |\mathcal X| \cdot c(\delta/2)^d.
\]

For every $x \in X$, let $\displaystyle \hat x = {\text{argmin}} \{d(x, \hat x_i) : 1 \leq i \leq N\}$. Observe that because $\hat x_1, ..., \hat x_N$ forms a $\delta$-cover, $d(x, \hat x) < \delta$. Hence for all $y \in B_r(x)$, $d(\hat x, y) \leq d(\hat x, x) + d(x, y) < \delta + r$. That is, $B_r(x) \subseteq B_{r+\delta}(\hat x)$. Similarly, $B_{r-\delta}(\hat x) \subseteq B_r(x)$. Therefore,
    \begin{equation} \label{eq:delta_cover}
         \mu \big(B_r(x)\big) - \mu \big(B_r(\hat x)\big) \leq \mu \big(B_{r+\delta}(\hat x)\big) - \mu \big(B_{r-\delta}(\hat x)\big) = \mu \big(B_{r+\delta}(\hat x) \setminus B_{r-\delta}(\hat x)\big).
    \end{equation}
    Let $S_r^\delta(\hat x) = B_{r+\delta}(\hat x) \setminus B_{r-\delta}(\hat x)$. Then
\begin{align*}
\Big|\mu&\big(B_r(x)\big) - \hat\mu_n\big(B_r(x)\big)\Big| \\
        &\leq\;  \Big|\mu\big(B_r(x)\big) - \mu\big(B_r(\hat x)\big)\Big| + \Big|\mu\big(B_r(\hat x)\big) - \hat \mu_n\big(B_r(\hat x)\big)\Big| + \Big | \hat \mu_n \big(B_r(\hat x)\big) - \hat \mu_n\big(B_r(x)\big)\Big|\\
        &\leq\; \Big|\mu\big(S_r^\delta(\hat x)\big)\Big| + \Big|\mu\big(B_r(\hat x)\big) - \hat \mu_n\big(B_r(\hat x)\big)\Big| + \Big | \hat \mu_n \big(S_r^\delta(\hat x)\big)\Big| & \\
        &\leq\ 2\Big|\mu\big(S_r^\delta(\hat x)\big)\Big| + \Big|\mu\big(B_{r}(\hat x)\big) - \hat \mu_n\big(B_{r}(\hat x)\big)\Big| + \Big | \mu\big(S_r^\delta(\hat x)\big) - \hat \mu_n \big(S_r^\delta(\hat x)\big)\Big|\\
        &\leq\; 2C\delta + \Big|\mu\big(B_{r}(\hat x)\big) - \hat \mu_n\big(B_{r}(\hat x)\big)\Big| + \Big | \mu\big(S_r^\delta(\hat x)\big) - \hat \mu_n \big(S_r^\delta(\hat x)\big)\Big| .
    \end{align*}
    Thus,
    \[
       \sup_{x \in X} \Big|\mu\big(B_r(x)\big) - \hat\mu_n\big(B_r(x)\big)\Big| \leq \max_{1 \leq j \leq N} \left( 2C\delta + \Big|\mu\big(B_{r}(\hat x_j)\big) - \hat \mu_n\big(B_{r}(\hat x_j)\big)\Big| + \Big | \mu\big(S_r^\delta(\hat x_j)\big) - \hat \mu_n \big(S_r^\delta(\hat x_j)\big)\Big| \right) 
    \]
    Recall that $\delta < \eps/4C$, so $\eps - 2C\delta > \eps/2$.
    Finally, by Lemma \ref{lm:empirical_measure_and_true_measure_bound}, we have that
    \begin{align*}
        \P&\left(\sup_{x\in X} \big|\mu(B_r(x)) - \hat\mu_n(B_r(x))\big| \geq \epsilon \right) \\
        &\leq\; \P \left( \max_{1 \leq j \leq N} \Big( 2C\delta + \Big|\mu(B_{r}(\hat x_j)) - \hat \mu_n(B_{r}(\hat x_j))\Big| + \Big | \mu(S_r^\delta(\hat x)) - \hat \mu_n (S_r^\delta(\hat x))\Big|\Big) \geq \epsilon \right) \\
        &\leq\; \P \left( \max_{1 \leq j \leq N} \Big( \Big|\mu(B_{r}(\hat x_j)) - \hat \mu_n(B_{r}(\hat x_j))\Big| + \Big | \mu(S_r^\delta(\hat x)) - \hat \mu_n (S_r^\delta(\hat x))\Big|\Big) \geq \frac\eps2 \right) \\
        &\leq\; \P \left( \max_{1 \leq j \leq N}  \Big|\mu(B_{r}(\hat x_j)) - \hat \mu_n(B_{r}(\hat x_j))\Big| \geq \frac\eps4 \right)  + \P \left( \max_{1 \leq j \leq N} \Big| \mu(S_r^\delta(\hat x)) - \hat \mu_n (S_r^\delta(\hat x))\Big| \geq \frac\eps4 \right) \\
        &\leq\; \frac{4}{\epsilon} \cdot  \E \left[ \max_{1 \leq j \leq N}  \Big|\mu(B_{r}(\hat x_j)) - \hat \mu_n(B_{r}(\hat x_j))\Big| \right]  + \frac {4}{\epsilon} \cdot \E \left[ \max_{1 \leq j \leq N} \Big| \mu(S_r^\delta(\hat x)) - \hat \mu_n (S_r^\delta(\hat x))\Big|\Big) \right] \\
        &\leq\; 2\,\frac{4}{\epsilon} \sqrt{\frac{\log(2N)}{2n}}
    \end{align*}
since if the sum of two terms exceeds $\eps/2$, then at least one must exceed $\eps/4$. We now use the Ahlfors bound on the number $N$ of points
\[
N \leq \frac1 c\left(\frac2\delta\right)^d = \frac1c \left(\frac{8C}\eps\right)^d \qquad \Ra \quad \log N \leq \log(1/c) + d \,\log(8C/\eps)
\]
if $\eps$ is so small that $\eps/4C < \delta_0$. Then, since $8/\sqrt 2\leq 6$, we have
\[
\P\left(\sup_{x\in X} \big|\mu(B_r(x)) - \hat\mu_n(B_r(x))\big| \geq \epsilon \right)
\leq 6\,\frac{\sqrt{\log(1/c) + d\,\log(8C/\eps)}}{\eps}\,\frac1{\sqrt n}.
\]

The result is now proved for $k=1$. If $k\geq 2$, we take $k$ centers $x_i$, nearest points $\hat x_i$ in the fixed set of centers, and observe that
\[
\bigcup_{i=1}^k B_r(x_i) \setminus \bigcup_{i=1}^kB_r(\hat x_i) \subseteq \bigcup_{i=1}^k \big(B_r(x_i)\setminus B_r(\hat x_i)\big) \subseteq \bigcup_{i=1}^k \big( B_{r+\delta}(\hat x_i) \setminus B_{r-\delta}(\hat x_i)\big),
\]
so
\[
\mu\left(\bigcup_{i=1}^k B_r(x_i) \setminus \bigcup_{i=1}^kB_r(\hat x_i)\right) \leq \sum_{i=1}^k \mu \big( B_{r+\delta}(\hat x_i) \setminus B_{r-\delta}(\hat x_i)\big) \leq 2Ck\delta
\]
and by an analogous calculation we get 
\begin{align*}
\bigg|\mu&\left(\bigcup_{i=1}^kB_r(x_i)\right) - \hat\mu_n\left(\bigcup_{i=1}^kB_r(x_i)\right)\bigg| \\
    &\leq 2Ck\delta + \left|(\mu-\hat\mu_n)\left(\bigcup_{i=1}^k B_r(\hat x_i)\right)\right| + \left|(\hat\mu_n -\mu) \left(\bigcup_{i=1}^k \big( B_{r+\delta}(\hat x_i) \setminus B_{r-\delta}(\hat x_i)\big)\right)\right|
\end{align*}
The subsets are now indexed by $k$-tuples of points $\hat x_i, \dots, \hat x_k$, of which there are fewer than $(c (2/\delta)^d)^k = c^k (2/\delta)^{dk}$, so assuming that $2Ck\delta < \eps/2$, the computation yields
\[
\P\left(\sup_{x_1,\dots,x_k\in X} \left|\mu\left(\bigcup_{i=1}^kB_r(x_i)\right) - \hat\mu_n\left(\bigcup_{i=1}^kB_r(x_i)\right)\right| \geq \epsilon \right)
\leq 6\,\frac{\sqrt{k\log(1/c) + dk\,\log(8Ck/\eps)}}{\eps\,\sqrt n}.
\]
\end{proof}

\subsection{Covering-based generalization bounds: Ambient geometry}

\begin{proof}[Proof of Theorem \ref{theorem generalization ambient balls}]
As $r+\delta<R$ and $O$ is an isometry, it suffices to prove the results locally for graphs.
We observe that for $x\in S^{m-1}\subseteq \R^m$, we have
\[
\frac{d}{dt}\big\|(tx, f(tx))\big\|^2 = \frac{d}{dt} \big(t^2 + \|f(tx)\|^2\big) = 2t + 2\,f(tx)^TDf(tx) x.
\]
The second term can be estimated as
\[
\big|f(tx)^TDf(tx) x\big| \leq\|f(tx)\| \,\|Df(tx)\|_{op}\|x\|\leq Lt\|x\|\,L\,\|x\| = L^2t,
\]
so 
\[
0<2(1-L^2)\,t \leq \frac{d}{dt}\big\|(tx, f(tx))\big\|^2 \leq 2(1+L^2)\,t.
\]
In particular, $\|(x,f(x))\|$ is growing monotonically in radial direction and for every $x\in S^{m-1}$, there exist unique values $r_-(x), r_+(x)$ such that
\[
\big\|(r_\pm x,\ f(r_\pm x))\big\|^2 = (r\pm \delta)^2
\]
with
\[
(r\pm\delta)^2 = \int_0^{r_\pm} \frac{d}{dt} \big\|(tx, f(tx))\big\|^2\dt \geq \int_0^{r_\pm} 2(1-L^2)t\dt = (1-L^2)r_\pm^2 \qquad \Ra\quad r_\pm \leq \frac{r\pm \delta}{\sqrt{1-L^2}}
\]
and analogously $r_\pm \geq \frac{r\pm\delta}{\sqrt{1+L^2}}$. Since $\|(x,f(x))\| \geq \|x\|$, we see that $r_+ \leq r+\delta<R$, i.e.\ $f$ is well-defined up to the radius $r_+$. Finally, we observe that
\[
(r+\delta)^2 = (r-\delta)^2 + \int_{r_-}^{r_+} \frac{d}{dt} \big\|(tx,f(tx))\big\|^2\dt \geq  (r-\delta)^2 +\int_{r_-}^{r_+}2(1-L^2)t\dt  
\]
meaning that 
\[
(r_+ - r_-)(r_++r_-) = r_+^2 - r_-^2 \leq \frac{(r+\delta)^2- (r-\delta)^2}{1-L^2} = \frac{4r\delta}{1-L^2}
\]
and hence 
\[
r_+-r_- \leq \frac{4r\delta }{(1-L^2)(r_++r_-)}\leq \frac{4r\delta}{(1-L^2)(r+\delta + r-\delta)/\sqrt{1+L^2}} = \frac{2\sqrt{1+L^2}}{1-L^2}\,\delta.
\]
Hence, we have
\begin{align*}
\H^m \big( \Gamma_f \cap B_{r+\delta}(0) \setminus B_{r-\delta}(0)\big) 
    &= \int_{S^{m-1}}\int_{r_-(x)}^{r_+(x)}\sqrt{\det\big(\id_{m\times m}+ Df^TDf(sx)\big)}\,s^{m-1}\ds \d\H^{m-1}_x\\
    &\leq m\omega_m \,\frac{2\sqrt{1+L^2}}{1-L^2}\,\delta \,\big(1+L^2)^{m/2}(r+\delta)^{m-1}
\end{align*}
where $m\omega_m$ is the $(m-1)$-dimensional area of $S^{m-1}$, $\frac{2\sqrt{1+L^2}}{1-L^2}\,\delta$ is the upper bound on the width of the shell in radial direction, $(1+L^2)$ is an upper bound on the eigenvalues of $\id_{m\times m} + Df^TDf$, and $r+\delta$ is an upper bound on $s$.
By a simpler version of the same argument, we have 
\begin{align*}
\H^m \big( \Gamma_f \cap B_s(0)\big) &= \int_{(\id,f)^{-1}(\Gamma_f \cap B_s(0))}\sqrt{\det(\id_{m\times m} + Df^TDf)}\dx \geq \int_{B_{s/\sqrt{1+L^2}}} 1\dx \\
&= \frac{\omega_m}{(1+L^2)^{m/2}}\,s^m.
\end{align*}
since $Df^TDf$ is positive semi-definite, i.e.\ all eigenvalues of $\id_{m\times m} + Df^TDf$ are at least $1$.

The first condition of Theorem \ref{theorem generalization covering} is therefore satisfied for the measure $\nu = \frac1v\,\H^m|_{\Gamma_f}$ with the constant $c = \frac{\omega_m}{(1+L^2)^{m/2}\,v}$ and the upper bound on $\mu$ is satisfied with
\[
C = 2m\omega_m (1+L^2)^{(m+1)/2}(1-L^2)^{-1}R^{m-1} A = 2m\omega_m(1+L^2)^{m/2}(1-L)^{-1}R^{m-1}A.
\]
\end{proof}

\subsection{Covering-based generalization bounds: Intrinsic geometry}

We begin by presenting generalization bounds for metric ball classifiers on compact manifolds with respect to the intrinsic Riemannian distance.

\begin{proof}[Proof of Corollary \ref{corollary ricci bound}]
Since $(M,g)$ is smooth and $M$ is compact, it has finite volume $v\in(0,\infty)$, a positive injectivity radius $\inj(M,g)$, and there exists $K^*$ such that the sectional curvatures of $M$ are bounded from above by $K^*$. 

Assume that $s< \inj(M,g)$. Then by the G\"unther-Bishop comparison theorem \cite[Theorem 3.101]{gallot1990riemannian}, we have $\H^d(B_s(x)) \geq v(K^*, d, s)$ for all $x\in M$ where $v(K^*, d,s)$ denotes the volume of a ball of radius $s$ in the $d$-dimensional model space of constant curvature $K^*$. Recall that
\begin{equation}\label{eq volume space forms}
v(K^*, d, s) = \begin{cases} d\omega_d \int_0^s \left(\frac{\sin(\sqrt{K^*}\sigma)}{\sqrt{K^*}}\right)^{d-1}\d\sigma  & K^* >0 \text{ and } s< \frac{\pi}{\sqrt{K^*}}\\ \omega_ds^d = d\omega_d \int_0^s\sigma^{d-1}\d\sigma & K^*=0\\ d\omega_d \int_0^s \left(\frac{\sinh(\sqrt{|K^*|}\sigma)}{\sqrt{|K^*|}}\right)^{d-1}\d\sigma& K^*<0\end{cases}
\end{equation}
where $\omega_d$ is the volume of the $d$-dimensional unit ball. The square root of curvature enters as curvature scales with $\lambda^{-2}$ if length is scaled by $\lambda$. The threshold $\pi/\sqrt{K^*}$ is the injectivity radius of the sphere of radius $1/\sqrt{K^*}$. 

Depending on $K^*$, we can choose $\delta_0 \leq \inj(M,g)$ such that $v(K^*, d, s) \geq \frac{\omega_d}2\,s^d$ for all $s< \delta_0$ since $\lim_{s\to 0^+} v(K^*, d,s)/(\omega_ds^d) = 1$ independently of $K^*$ as $\sin'(0) = \sinh'(0) = 1$. Thus the Borel probability measure $\nu(B) = \H^d(B)/v$ satisfies the first assumption of Theorem \ref{theorem generalization covering} with constant $c = \omega_d/2v$ for $\delta<\delta_0$.

Conversely, if $r+\delta < \inj(M,g)$, we deduce from \cite[Lemma 34, Chapter 9]{petersen2006riemannian} that
\begin{equation}\label{eq curvature and volume of shells}
\H^d\big(B_{r+\delta}(x)\setminus B_{r-\delta}(x)\big) \leq v(K, d, r+\delta) - v(K, d, r-\delta),
\end{equation}
just as in the proof of \cite[Lemma 35, Chapter 9]{petersen2006riemannian}. In the case $K^*> 0$, we note that the restriction $s<\pi/\sqrt{K^*}$ in \eqref{eq volume space forms} is automatically satisfied in our situation since
\[
\inj(M,g) \leq \diam_g(M) \leq \frac{\pi}{\sqrt{K}}
\]
by a theorem of Myers, see e.g.\ \cite[Theorem 25]{petersen2006riemannian}. The only ingredients in the proofs of \cite[Lemma 35]{petersen2006riemannian} are \cite[Lemma 34]{petersen2006riemannian}, the radial isometry property of the exponential map and a pointwise inequality on the volume form of $(M,g)$ (which is well-defined on the orientable segment $B_{r+\delta}(x)$ of $M$ and induces the standard volume/Hausdorff measure). It thus applies not only to balls, but also to spherical shells, and \eqref{eq curvature and volume of shells} follows just as \cite[Lemma 35]{petersen2006riemannian}.
Now we can estimate
\[
\mu\big(B_{r+\delta}(x)\setminus B_{r-\delta}(x)\big) \leq Ad\omega_d \int_{r-\delta}^{r+\delta}\phi_{K}(s)^{d-1}\ds\quad\text{where } \phi_{K}(s) = 
\begin{cases}
\sin(\sqrt{K}s)/\sqrt{K} & K>0\\ s&K=0\\\sinh(\sqrt{|K|}s)/\sqrt{|K|} & K<0.
\end{cases}
\]
If $\delta < r$, the somewhat coarse bound in the statement of the result is achieved.
\end{proof}

The second proof in this appendix concerns situations where intrinsic distances are only approximated.

\begin{proof}[Proof of Theorem \ref{theorem graph approximation of sub-manifold}] 
The proof of Corollary \ref{corollary ricci bound} establishes that the assumptions of Theorem \ref{theorem generalization covering} are satisfied with constants $c, C$ and uses that the conclusion of Theorem \ref{theorem generalization covering} applies. In this version of the result, we exploit that the assumptions also apply.

Note that 
\[
x_j \in B_i \qquad \LRa \quad d_{ij} < r \qquad \Ra\quad r-\alpha \eps/k < d_{(M,g)}(x_i, x_j) < r + \alpha\eps/k,
\]
with probability at least $1-\gamma$, so
\[
\hat \mu_n(B_{r-\alpha\eps/k}(x_i)) \leq \hat\mu_n(\{x_j : j\in B_i\}) = \frac{|B_i|}{n} \leq \hat \mu_n(B_{r+\alpha\eps/k}(x_i))
\]
with probability at least $1-\gamma$. 
By assumption, we have
\[
\mu(B_{r+\alpha\eps/k} (x_i)) - \mu(B_r(x_i)) \leq C\,\frac{\alpha\eps}k =\frac\eps {2k}, \qquad \mu(B_{r-\alpha\eps/k} (x_i)) - \mu(B_r(x_i)) \geq -\frac\eps{2k}
\]
and analogously 
\[
\mu\left(\bigcup_{i\in I} B_{r+\alpha\eps/k}(x_i)\right) -\frac\eps2 \leq 
\mu\left(\bigcup_{i\in I} B_r(x_i)\right) \leq \mu\left(\bigcup_{i\in I} B_{r-\alpha\eps/k}(x_i)\right) +\frac\eps2,
\]
i.e.\ it suffices to show that $\hat\mu_n$ is margin within $\eps/2$ on the sets $B_{r\pm \alpha\eps/k}(x_i)$. The result of Lemma \ref{lm:empirical_measure_and_true_measure_bound} cannot be applied directly since the sets on which the measures should be close are not given a priori, but depend on the dataset itself.

We compute
\begin{align*}
\mathbb E &\left[\exp \left(\lambda \big(\hat\mu_n(B_{r+\alpha\eps/k}(x_i)) - \mu(B_{r+\alpha\eps/k}(x_i))\big)\right)\right]\\
    &= \E  \left[\exp \left(\frac\lambda n\left(\sum_{j=1}^n 1_{\{d_{(M,g)}(x_i,x_j)\leq r+\alpha\eps/k\}} - \mu(B_{r+\alpha\eps/k}(x_i))\right)\right)\right]\\
    &= \E\left[\E  \left[\exp \left(\frac\lambda n\left(\sum_{j=1}^n 1_{\{d_{(M,g)}(x_i,x_j)\leq r+\alpha\eps/k\}} - \mu(B_{r+\alpha\eps/k}(x_i))\right)\right) \bigg| x_i\right]\right]\\
    &= \E\left[\prod_{j=1}^n\E\left[ \exp\left(\frac\lambda n\big(1_{\{d_{(M,g)}(x_i,x_j)\leq r+\alpha\eps/k\}} - \mu(B_{r+\alpha\eps/k}(x_i))\big)\right)\bigg|x_i\right]\right]\\
    &\leq \E\left[\exp\left(\frac\lambda n \big(1- \mu(B_{r+\alpha\eps/k}(x_i))\big)\right)\right]\prod_{j\neq i} \exp\left(\frac{\lambda^2}{8n^2}\right)\\
    &\leq \exp\left(1+(n-1)\frac{\lambda^2}{8n^2}\right) \leq \exp(1+\lambda^2/8n)
\end{align*}
since $1_{d_{(M,g)}(x_i,x_i) <r}\equiv 1$ and $1_{d_{(M,g}(x_i,x_j)} - \mu(B_{r+\alpha_\eps/k}(x_i))$ is a sub-Gaussian random variable of mean zero, conditioned on $x_i$.
The same argument applies to 
\[
\mu(B_{r+\alpha\eps/k}(x_i)) - \hat\mu_n(B_{r-\alpha\eps/k}(x_i)).
\]
This gives us $2n$ variables to take the maximum over (as we are only worried about overestimating the larger ball and underestimating the smaller ball). In particular:
\[
\E\left[\max_{1\leq i\leq n} \left|\mu(B_r(x_i)) -  \frac{|B_{i}|}n\right| \right] \leq \sqrt{\frac{\log (2en)}n}.
\]
The Lemma now follows by Markov's inequality in the case $k=1$ as
\begin{align*}
\P&\left(\max_{K\subseteq\{1,\dots,n\},\ |K| = 1}\left|\mu\left(\bigcup_{i\in I}B_r(x_i)\right) - \frac{|\bigcup_{i\in I}B_i|}n\right|\geq \eps\right)\\
    &\leq \P\left(\max_{i,j}|d_{ij}-d_{(M,g)}(x_i,x_j)| \geq \frac{\alpha\eps}k\right)\\
    &\qquad + \P\left(\max_{1\leq i}\max\left\{(\mu - \hat\mu_n)(B_{r-   \alpha\eps/k}(x_i),\ (\mu - \hat\mu_n) (B_{r+\alpha\eps/k}(x_i)\right\}\geq \frac\eps2\right)\\
    &\leq \gamma + \frac2\eps\,\min_{\lambda>0}\frac{\log (2en)}{\lambda} + \frac{\lambda}{8n}\\
    &= \gamma + \frac2\eps\,\sqrt{\frac{\log(2en)}{2n}}.
\end{align*}
For $k>1$, we use the same argument as in Theorem \ref{theorem generalization covering}: While it is not sufficient to show that the estimates are accurate for balls due to the possibility of `overlap', the analysis remains essentially intact since it relies only on symmetric differences having small measure, which is preserved under finite unions.

We consider unions of up to $k$ balls, indexed by $I\in\{0, \dots,n\}^k$. This is an overestimate of the actual size of the index set due to permutation invariance, but mild as we will take the logarithm, and yields the estimates
\[
\E\left[\max_{K\subseteq\{0,\dots, n\},\ |K| = k} \left|\mu\left(\bigcup_{i\in I}B_r(x_i)\right) - \frac{|\bigcup_{i\in I}B_i|}n\right|\right] \leq \sqrt{\frac{k\,\log(2en)}{2n}}
\]
and thus ultimately
\begin{align*}
\P&\left(\max_{K\subseteq\{1,\dots,n\},\ |K| = 1}\left|\mu\left(\bigcup_{i\in I}B_r(x_i)\right) - \frac{|\bigcup_{i\in I}B_i|}n\right|\geq \eps\right) \leq \gamma + \frac1\eps \sqrt{\frac{2k\log(2en)}n}.
\end{align*}
So far, we have considered the direct generalization, estimating discrepancies at a finite collection of centers $x_i$. This may often yield tight bounds in practice, but we observe that the statement of Corollary \ref{corollary ricci bound} yields guarantees for the generalization of {\em all} metric balls with constants which depend on geometric quantities of $M$, but scale with $n^{-1/2}$ rather than $\sqrt{(\log n)/n}$. We assume that the same bounds apply to the radii $r_\pm = r\pm \alpha\eps/k$ and with $\eps/2$, so we choose $\eps$ smaller if needed. By a union bound, the constant additionally increases by a factor $2$.
\end{proof}

\end{document}